\documentclass[10pt,twocolumn,letterpaper]{article}

\usepackage{cvpr}              % To produce the CAMERA-READY version
\usepackage{url}
\usepackage{graphicx}
\usepackage{booktabs}
\usepackage{amsopn}
\usepackage{makecell}
\usepackage[table]{xcolor}
\usepackage{multirow}
\usepackage{amssymb}          % For \checkmark
\usepackage{pifont}           % For \ding{55} (cross mark)
\usepackage[dvipsnames]{xcolor} % For colors like ForestGreen and red
\usepackage{arydshln}

\newcommand{\ours}{SAM-WM\xspace}
\definecolor{OurColor}{RGB}{232, 240, 254}
\definecolor{OracleColor}{RGB}{254, 254, 190}

\definecolor{cvprblue}{rgb}{0.21,0.49,0.74}
\usepackage[pagebackref,breaklinks,colorlinks,allcolors=cvprblue]{hyperref}

\def\paperID{5704} % *** Enter the Paper ID here
\def\confName{CVPR}
\def\confYear{2027}

\title{World Models on Segmentation Features enable Mask-Guided Planning}

\author{
  Lorenzo Bianchi$^{1,2}$ \quad
  Luca Barsellotti$^{1}$ \quad
  Fabrizio Falchi$^{1}$ \quad
  Nicola Messina$^{1}$ \quad
  Fabio Carrara$^{1}$ \vspace{0.5em} \\
  $^{1}$CNR-ISTI, Italy \qquad
  $^{2}$University of Pisa, Italy \qquad \\
  {\tt\small \{name.surname\}@isti.cnr.it}
}

\begin{document}
\maketitle
% Abstract
\begin{abstract}
Latent world models typically rely on full RGB goal images to guide trajectory optimization, an assumption that is impractical in real-world scenarios and highly sensitive to task-irrelevant visual shifts. In this work, we show that mask-based visual planning offers a robust and practical alternative, provided the optimization landscape is guided by an informative geometric cost function. By employing distance-aware formulations like Generalized Intersection over Union (gIoU), the planner receives continuous, non-local optimization signals across the scene to drive effective trajectory search. Building on this principle, we introduce SAM-WM, an action-conditioned world model that replaces goal images with language-grounded destination masks. By learning forward dynamics directly over the dense latent representations of a frozen Segment Anything 3 (SAM3) backbone, SAM-WM pairs action-conditioned feature forecasting with promptable mask decoding to evaluate candidate plans under a gIoU objective via the Cross-Entropy Method. Across four diverse navigation, reaching, and manipulation benchmarks, SAM-WM substantially outperforms naive mask-adapted world models baselines, while matching or exceeding privileged RGB-goal models on complex spatial tasks without ever observing a target image. The source code is available at:
\url{https://lorebianchi98.github.io/SAM-WM/}.
\end{abstract}

% Main Sections
\section{Introduction}

Predictive world models have emerged as a transformative paradigm for robotic decision making. By learning environment transitions from offline data, these architectures forecast future latent states conditioned on past observations and candidate actions. This enables real-time Model Predictive Control (MPC): rather than relying on reactive policies or physical trial-and-error, an agent internally simulates rollouts to optimize trajectories directly toward a desired outcome. Because physical domains cannot easily be reduced to low-dimensional state vectors, recent frameworks successfully execute MPC directly over learned visual representations, driving control from raw camera observations.

Despite these advances, current visual world models suffer from a fundamental deployment bottleneck: the visual goal-image assumption. Existing methods treat control as a visual matching game, requiring a pixel-perfect photograph of the completed target scene to serve as a latent feature goal. In practical robotics, capturing such an image in advance is often unfeasible, and matching across full feature representations inevitably forces the optimizer to account for irrelevant background details alongside the object of interest.

% Despite these advances, current visual world models suffer from a fundamental deployment bottleneck: the visual goal-image assumption. Existing methods treat control as a visual matching game, requiring a pixel-perfect photograph of the completed target scene. In practical robotics, capturing such an image in advance is often unfeasible. Moreover, because planning metrics compute distances across full latent frames, their optimization landscapes are hyper-sensitive to task-irrelevant visual shifts, such as moving shadows, lighting changes, or background clutter, that distort the underlying feature space.

Humans do not specify goals through photographs, but through language and spatial arrangements (e.g., "\textit{move the blue block into the center slot}"). Bridging this gap demands a world model that disregards visual clutter and plans purely through the lens of semantic geometry.

% In this paper, we introduce \ours, an action-conditioned world model that predicts language-grounded segmentation features rather than global visual embeddings. Built on top of recent breakthroughs in open-vocabulary segmentation, \ours learns to forecast how distinct visual regions deform and translate under robotic actions.

We argue that visual world modeling should move away from the restrictive assumption of goal images, which may be difficult, if not impossible, to obtain in practical robotic scenarios. We deem that an alternative, more practical goal specification is preferable in many downstream scenarios. Specifically, in this work, we explore textual descriptions and binary masks as a more realistic way to identify the object of interest and its desired target location. By jointly exploiting semantic identity and geometric positioning, the planning objective can be more directly defined around the task-relevant entities.
% By jointly exploiting semantic identity and geometric positioning, the planning objective can be more easily defined, and the control optimization problem becomes inherently more robust to extraneous visual distractor shifts.

Crucially, we demonstrate that open-vocabulary mask planning is practically feasible and achieves comparable performance with image-conditioned approaches despite requiring significantly less information at test time---as destination masks can simply be drawn or sketched by a human user on the initial frame. This parity is achievable through an action-conditioned latent world model that accurately forecasts dynamics and decodes masks from language prompts, paired with an appropriate geometric cost function that supplies well-behaved distance signals during trajectory optimization.

To realize this formulation in practice, we introduce \ours (SAM-World Model). Our system learns action-conditioned transition dynamics directly over the dense feature representations of a frozen foundation model (SAM3), decoding open-vocabulary target masks on the fly to guide zero-order Model Predictive Control via Generalized Intersection over Union (gIoU).

% Our core insight is that by predicting localized segmentation features, we can completely eliminate the need for a target image at inference time. Instead, a user specifies a goal using a simple text query to isolate the target object (e.g., "the T-shaped block") alongside a binary destination mask. During online planning, our model projects candidate action sequences forward, decodes the predicted object masks, and evaluates them using a Generalized Intersection over Union (gIoU) cost function. Because gIoU provides a continuous, monotonic gradient even when shapes have zero physical overlap, it serves as an exceptionally clean optimization landscape for zero-order sampling algorithms like the Cross-Entropy Method (CEM).

In summary, our key contributions are as follows:
\begin{itemize}
    \item We formulate the visual planning problem around language-queried destination masks, eliminating the impractical requirement of pixel-perfect target images.
    \item We analyze the optimization dynamics of mask-based planning, demonstrating that Generalized Intersection over Union (gIoU) provides a well-behaved, non-local cost landscape across disjoint states.
    \item We instantiate this paradigm with SAM-WM, an action-conditioned world model trained directly on the dense feature space of a frozen SAM3 backbone. Across four diverse 2D and 3D control environments, SAM-WM substantially outperforms existing mask-adapted baselines and matches or exceeds the success rates of models that rely on privileged, full-scene RGB goal images.
\end{itemize}
% \begin{itemize}
%     \item We introduce \ours{}, an action-conditioned world model that replaces pixel-perfect target images with an open-vocabulary text query and a binary destination mask.
%     \item We learn latent dynamics directly within the dense feature space of a frozen SAM3 backbone, forecasting promptable segmentation features without pixel-level generation or decoder loops during training.
%     \item We use Generalized Intersection over Union (gIoU) on decoded object masks as a planning cost, giving the optimizer a smooth guide to align objects even when shapes do not overlap.
%     \item Across four control environments, \ours{} significantly outperforms mask-based baselines while remaining competitive with world models that require full RGB goal images.
% \end{itemize}
\section{Related Work}
\label{sec:related}

\subsection{Joint Embedding Predictive Architectures for Visual Planning}
% Self-supervised vision transformers such as DINO~\citep{caron2021emerging}, DINOv2~\citep{oquab2024dinov2}, its register-token variant~\citep{darcet2024registers}, and DINOv3~\citep{simeoni2025dinov3} learn features that combine spatial and geometric structure, such as object boundaries and scene layout, with semantic understanding, all without labels. This combination makes them an attractive substrate for building world models directly in feature space, thereby avoiding much of the cost and instability associated with pixel-level video generation.

Joint Embedding Predictive Architectures (JEPAs)~\citep{lecun2022path} offer an effective paradigm for visual world modeling by forecasting transitions directly in representation space rather than generating pixels. Operating entirely in feature space avoids the heavy compute, visual artifacts, and training instability of generative video rollouts. 

A natural substrate for JEPA-style world models is provided by the DINO family of self-supervised vision transformers~\citep{caron2021emerging,oquab2024dinov2,darcet2024registers,simeoni2025dinov3}. These foundation models learn representations that naturally combine semantic understanding with fine spatial and geometric structure, such as object boundaries and scene layout, all without manual labels.
DINO-WM~\citep{zhou2024dinowm} trains a transition model over frozen DINOv2 patch features and plans by rolling the model forward and matching predicted features against those extracted from a goal image. DINO-World~\citep{baldassarre2025dinoworld} scales the same idea to large, uncurated video datasets and fine-tunes the predictor into an action-conditioned planner. A related family of Joint Embedding Predictive Architectures~\citep{lecun2022path}, including V-JEPA~\citep{bardes2024vjepa,assran2025vjepa2,murlabadia2026vjepa21}, learns comparable dynamics through video feature prediction at a much larger scale.

Other work asks how much of this machinery is actually necessary. LeWM~\citep{maes2026lewm} trains an end-to-end JEPA directly from pixels using only two loss terms, while planning up to 48 times faster than world models built on frozen foundation-model backbones. PLDM~\citep{sobal2025pldm}, following an earlier analysis of failure modes in JEPA training under static distractors~\citep{sobal2022slowfeatures}, compares JEPA-based planning with offline reinforcement learning on reward-free data. C-JEPA~\citep{nam2026cjepa} further extends masked feature prediction from patches to object-level slots.

% Despite their architectural and training differences, these world models formulate the goal through target observations. In this way, the user must provide an image of the desired outcome, and the planner is rewarded for matching its predicted features to the features of that image as closely as possible. This dependence on image goals motivates approaches that retain the spatial grounding of visual features while supporting more flexible specifications of the desired outcome.
Despite architectural differences, these world models rely on target visual observations, requiring users to supply a complete goal image to guide feature matching. This rigid dependence motivates approaches that preserve the spatial richness of visual features while enabling more flexible, non-image goal specifications.

\subsection{Forecasting Segmentation and Scene Structure}

% A complementary line of work uses pretrained visual features not for planning toward an image goal, but for forecasting the future structure of a scene. \DINO-Foresight~\citep{karypidis2024dinoforesight} and VFMF~\citep{boduljak2025vfmf} forecast future DINOv2 features to anticipate scene-understanding outputs such as semantic segmentation and depth. VFMF additionally uses flow matching to sample multiple plausible futures rather than producing a single deterministic prediction.
A complementary line of work uses pretrained visual features not for planning toward an image goal, but for forecasting the future structure of a scene. While state-of-the-art promptable segmentation relies predominantly on the Segment Anything family~\citep{kirillov2023sam,ravi2024sam2,carion2025sam3} to query representations and extract dense object masks, existing approaches that forecast future scene structure still depend almost exclusively on self-supervised representations such as DINOv2. For instance, DINO-Foresight~\citep{karypidis2024dinoforesight} and VFMF~\citep{boduljak2025vfmf} forecast future DINOv2 features to anticipate downstream scene-understanding outputs like semantic segmentation and depth, with VFMF employing flow matching to sample multiple plausible futures.

These methods confirm that feature-space forecasting can remain grounded in dense, per-pixel semantics rather than relying only on an abstract global representation. This property is especially relevant for tasks in which the desired outcome refers to particular objects or regions of a scene.

However, existing future-segmentation methods do not explore whether features from promptable segmentation models like SAM-3~\citep{carion2025sam3}, which natively support open-vocabulary text querying, can themselves serve as an effective substrate for forward predictive modeling. Moreover, they are neither action-conditioned nor integrated into closed-loop control: they predict how a fixed, closed set of semantic categories will evolve passively, rather than forecasting the consequences of specific agent actions. Consequently, while they demonstrate that dense spatial predictions are feasible in latent space, they do not connect those representations to controllable actions, language-guided prompting, or flexible goal-directed planning.

\section{Method}
\label{sec:method}

% \subsection{Preliminaries}

% We consider vision-based control tasks under partial observability. At timestep $t$, the agent receives a raw visual observation $o_t \in \mathcal{O}$ and executes a continuous action $a_t \in \mathcal{A}$. The environment's underlying dynamics are captured by an unknown transition distribution $p(o_{t+1} \mid o_{\leq t}, a_{\leq t})$, which dictates future observations based on the history of observations and actions. Our objective is to learn an action-conditioned predictive model from an offline trajectory dataset and use it for online planning.

% Unlike conventional visual world models that rely on a complete target image $o_g \in \mathcal{O}$ at test time~\citep{zhou2024dinowm,maes2026lewm,sobal2025pldm}, our system removes the requirement that the desired outcome be provided as a goal image. Instead, each task is specified by a natural-textual query identifying the object of interest and a binary mask defining its desired destination.

% For an arbitrary episode, the user provides a natural-textual query $l$, such as ``the T-shaped block,'' together with a binary spatial destination mask $M_g \in \{0,1\}^{H_o \times W_o}$ indicating the desired image-space region for that object. Given these specifications and an initial observation $o_0$, the agent aims to optimize an action sequence $a_{0:T-1} = (a_0,\ldots,a_{T-1})$ whose predicted outcome places the queried object within the destination region. Planning is therefore performed in an object-centric geometric space rather than by matching the appearance of a complete target image.

We introduce a mask-based visual planning framework that enables robotic control directly from language queries and spatial destination masks, bypassing the need for complete target images. In Section~\ref{sec:problem_formulation}, we formalize our problem setting and mask-based task specification. Section~\ref{sec:planning_paradigm} introduces our planning framework, describing its core architecture components (Section~\ref{sec:framework_components}), the feature-space training objective (Section~\ref{sec:training_objective}), and the geometric cost functions used for trajectory optimization (Section~\ref{sec:trajectory_optimization}).
% Finally, Section~\ref{sec:oracle} introduces an oracle planner that establishes an empirical reference for this formulation.

\begin{figure*}[!ht]
    \centering
    \includegraphics[width=\linewidth,page=1]{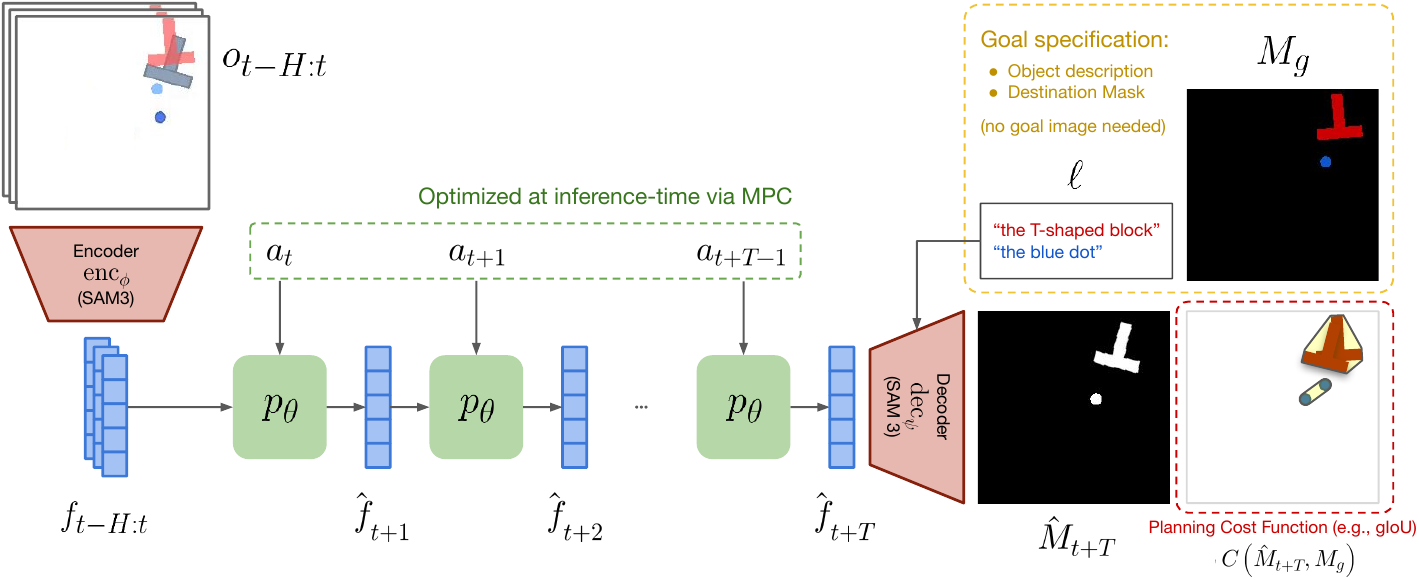}
% \caption{\textbf{Architecture of \ours}. Given an RGB observation $o_t$, the frozen SAM3 image encoder $\operatorname{enc}_{\phi}$ produces a dense feature map $f_t$. The action-conditioned transition model $p_{\theta}$ rolls these features forward under candidate actions $a_{t:t+T-1}$, producing predicted future features $\hat{f}_k$. Conditioned on the textual query $l$, the frozen SAM3 mask decoder $\operatorname{dec}_{\psi}$ extracts a predicted binary object mask $\hat{M}_k$. During MPC, candidate sequences are evaluated by comparing the terminal predicted mask $\hat{M}_{t+T}$ with the user-specified destination mask $M_g$.}
\caption{\textbf{Architecture of \ours.} At timestep $t$, given a history of $H$ recent RGB observations $o_{t-H+1:t}$, the frozen SAM3 image encoder $\operatorname{enc}_{\phi}$ extracts dense feature maps $f_{t-H+1:t}$. Conditioned on candidate action sequences $a_{t:t+T-1}$, the transition model $p_{\theta}$ forecasts future latent features $\hat{f}_{t+1:t+T}$. Guided by textual query $l$, the frozen SAM3 mask decoder $\operatorname{dec}_{\psi}$ decodes predicted object masks $\hat{M}_k$. 
During MPC, candidate plans are evaluated by computing the gIoU between the terminal predicted mask $\hat{M}_{t+T}$ and the target mask $M_g$.}
    \label{fig:arch}
\end{figure*}

\subsection{Problem Setting and Formulation}
\label{sec:problem_formulation}
\paragraph{Preliminaries.}
Following prior work in visual world models~\citep{zhou2024dinowm,maes2026lewm,sobal2025pldm}, we consider vision-based control tasks under partial observability. At timestep $t$, the agent receives a raw visual observation in the form of an RGB image $o_t \in \mathcal{O}$ and executes a continuous action $a_t \in \mathcal{A}$. The environment dynamics follow an unknown transition distribution $p(o_{t+1} \mid o_{\le t}, a_{\le t})$, which governs future observations given the history of interactions. The goal is to learn an action-conditioned predictive world model from an offline dataset of unannotated trajectories and deploy it for online closed-loop planning.

\paragraph{Problem Formulation.}
Unlike conventional visual world models that require a complete, photorealistic goal image $o_g \in \mathcal{O}$ at test time~\citep{zhou2024dinowm,maes2026lewm,sobal2025pldm}, our system specifies tasks via an object-centric interface. Specifically, each task is defined by a natural-language query $l \in \mathcal{L}$ identifying the object of interest (\textit{e.g.}, ``the T-shaped block'') together with a binary destination mask $M_g \in \{0, 1\}^{H_o \times W_o}$ delineating its target footprint in image space. Given an initial observation $o_0$, the agent aims to optimize an action sequence $a_{0:T-1} = (a_0, \dots, a_{T-1})$ such that the predicted final state aligns the queried object with the destination mask $M_g$, guiding planning purely in geometric space rather than matching global visual appearance.

\subsection{Mask-based World Model}
\label{sec:planning_paradigm}

Following the predictive paradigm of DINO-WM~\citep{zhou2024dinowm}, our framework encodes observations into dense feature maps and forecasts their forward evolution under candidate actions. Unlike standard visual world models that plan via full goal-image feature matching, we introduce a promptable mask decoder that extracts the spatial segmentation of a language-queried object from predicted features, enabling direct geometric planning against a destination mask. An overview of this overall workflow is illustrated in Figure~\ref{fig:arch}.

\subsubsection{Framework Components}
\label{sec:framework_components}
Formally, this architecture is defined by three modular operators:

\begin{itemize}
    \item \textbf{Visual Feature Encoding:} A deterministic visual encoder $\operatorname{enc}_{\phi}: \mathcal{O} \to \mathbb{R}^{N \times E}$, parameterized by weights $\phi$, maps a high-dimensional observation $o_t \in \mathcal{O}$ to a spatially structured latent representation:
    \begin{equation}
        f_t = \operatorname{enc}_{\phi}(o_t), \qquad f_t \in \mathbb{R}^{N \times E},
        \label{eq:general-encoder}
    \end{equation}
    where $N$ denotes the total number of spatial feature tokens and $E$ represents the token embedding dimension.

    \item \textbf{Latent Feature Transition Modeling:} An action-conditioned dynamics predictor $p_\theta$, parameterized by learnable weights $\theta$, forecasts the temporal evolution of visual features over a discrete history window of length $H \in \mathbb{N}_{\ge 1}$. Conditioned on a sequence of consecutive latent feature maps $\hat{f}_{k-H+1:k}$ and corresponding control inputs $a_{k-H+1:k}$, the model autoregressively predicts the future feature representation for each step $k \in \{t, \dots, t+T-1\}$:
    \begin{equation}
        \hat{f}_{k+1} = p_\theta\left(\hat{f}_{k-H+1:k}, \, a_{k-H+1:k}\right),
        \label{eq:general-transition}
    \end{equation}
    where $\hat{f}$ denotes a predicted latent state, with $\hat{f}_i = f_i$ for all observed historical timesteps $i \le t$.

    \item \textbf{Language-Grounded Mask Decoding:} A promptable decoding operator $\operatorname{dec}_{\psi}$, parameterized by weights $\psi$, projects a predicted latent feature map $\hat{f}_{k}$ into a spatial binary mask conditioned on a textual query $l \in \mathcal{L}$:
    \begin{equation}
        \hat{M}_{k} = \operatorname{dec}_{\psi}\left(\hat{f}_{k}, \, l\right), \qquad \hat{M}_{k} \in \{0, 1\}^{H_o \times W_o},
        \label{eq:general-decode}
    \end{equation}
    where $H_o$ and $W_o$ denote the spatial height and width of the target image canvas, and $\hat{M}_{k}(u, v) = 1$ indicates that pixel coordinate $(u, v)$ belongs to the semantic entity referenced by query $l$.
\end{itemize}

% \subsection{Mask-based World Model}
% \label{sec:architecture}

% \ours avoids both global visual feature matching and pixel-level reconstruction. Instead, it models world dynamics directly within the dense visual feature space of a frozen Segment Anything 3 (SAM3) foundation model.

% Given an observation $o_t$, the frozen SAM3 image encoder produces a dense feature map $f_t$. An action-conditioned transition model then predicts how these features evolve under a sequence of actions, producing future feature maps $\hat{f}_{t+\tau}$. Finally, the frozen SAM3 mask decoder uses the textual query $l$ to extract a binary mask $\hat{M}_{t+\tau}$ for the object of interest. These three stages are depicted in Figure~\ref{fig:arch} and introduced in detail below.

\subsubsection{Training Objective}
\label{sec:training_objective}
The transition model is trained entirely offline via teacher forcing on unannotated observation-action sequences. Given ground-truth targets $f_{t+1} = \operatorname{enc}_{\phi}(o_{t+1})$ and model predictions $\hat{f}_{t+1}$, the network is optimized by minimizing the feature-space mean squared error
\begin{equation}
    \mathcal{L}_{\mathrm{pred}} = \left\| \hat{f}_{t+1} - f_{t+1} \right\|_2^2.
    \label{eq:prediction-loss}
\end{equation}
Crucially, training is performed purely in feature space, avoiding the cost and instability of pixel-level reconstruction and bypassing decoder evaluations during training.

\subsubsection{Trajectory Optimization via Geometric Costs}
\label{sec:trajectory_optimization}

During deployment, following prior works~\citep{zhou2024dinowm, sobal2025pldm, maes2026lewm}, online planning is performed using receding-horizon Model Predictive Control (MPC) with the Cross-Entropy Method (CEM) over a planning horizon $T$. At each decision step, CEM samples $N_{\text{cand}}$ candidate action sequences $a_{t:t+T-1}^{(j)}$, unrolls the feature transition model forward to predict terminal representations $\hat{f}_{t+T}^{(j)}$, and decodes corresponding candidate destination masks $\hat{M}_{t+T}^{(j)}$. Candidate trajectories are then scored by a cost function $\text{C}(\hat{M}_{t+T}^{(j)}, M_g)$ that directly quantifies the geometric alignment between the predicted mask and the target destination.

In principle, several mask-based objectives can guide trajectory evaluation:
\begin{itemize}
    \item \textbf{IoU:} $C = 1 - \operatorname{IoU}(\hat{M}, M_g) = 1 - \frac{|\hat{M} \cap M_g|}{|\hat{M} \cup M_g|}$, measuring the direct overlap between binary masks.
    \item \textbf{MSE:} The mean squared error across discrete binary mask pixels, $C = \|\hat{M} - M_g\|_2^2$.
    % \item \textbf{MSE (unthresholded):} The error between continuous, confidence-weighted soft probability maps and the target mask, $C = \|M_{\text{soft}} - M_g\|_2^2$.
    \item \textbf{Generalized IoU (gIoU):} $C = 1 - \operatorname{gIoU}(\hat{M}, M_g)$. For two binary masks $A$ and $B$, letting $D(A, B)$ denote the convex hull of their union, the metric is defined as:
    \begin{equation}
        \operatorname{gIoU}(A, B) = \frac{|A \cap B|}{|A \cup B|} - \frac{|D(A, B) \setminus (A \cup B)|}{|D(A, B)|}.
        \label{eq:giou}
    \end{equation}
\end{itemize}

Among these candidates, we find that Generalized Intersection over Union (gIoU) provides significantly superior optimization dynamics (see Appendix~\ref{sec:ablation_cost} for a detailed comparative ablation). While standard overlap objectives and pixel MSE flatten into uninformative plateaus whenever masks do not intersect, the second term in Eq.~\eqref{eq:giou} penalizes the unoccupied volume within $D(A, B)$. This guarantees a smooth, distance-aware gradient that can guide the optimizer toward the target even across completely disjoint initial configurations. Accordingly, we adopt the gIoU planning cost:
\begin{equation}
    C\left(a_{t:t+T-1}^{(j)}\right) = 1 - \operatorname{gIoU}\left(\hat{M}_{t+T}^{(j)}, M_g\right).
    \label{eq:giou-cost}
\end{equation}
For tasks involving multiple destination targets ($M > 1$), individual mask penalties are combined into a single scalar cost via area-proportional weighting (see Appendix~\ref{sec:ablation_weighting} for details and analysis). The agent executes the first action of the best-performing trajectory and replans at the subsequent timestep in a receding-horizon fashion.

\section{Experiments}
\label{sec:experiments}

We evaluate our mask-based visual planning framework on four vision-based control environments spanning navigation, reaching, and object manipulation: Two-Room~\citep{sobal2022slowfeatures}, Reacher~\citep{tassa2018deepmind}, Push-T~\citep{chi2025diffusion}, and OGBench-Cube~\citep{park2025ogbench}. Our experiments address two questions: (i) whether language-grounded destination masks provide a viable alternative to complete goal images, and (ii) 
% whether SAM3 features offer a more effective representation for mask-guided planning than adapting an existing DINO-based world model to the same goal specification.
whether visual features from segmentation models like SAM3 are rich enough to predict future states while still allowing accurate mask extraction from those predictions.

\subsection{Implementation Details}
\label{sec:implementation}

To ensure a fair and rigorous comparison, our predictor architecture, training hyperparameters, and planning solver configuration strictly mirror those established by LeWorldModel (LeWM)~\citep{maes2026lewm} and are shared identically across all evaluated baselines. Detailed per-environment dataset statistics, textual prompts, and CEM parameters are summarized in Table~\ref{tab:implementation_details} (Appendix~\ref{appendix:envs}).

\subsubsection{Evaluated Models}

\paragraph{Oracle Planner}
\label{sec:oracle}

To isolate the structural efficacy of mask-level geometric planning from potential neural approximation errors, we formalize an \emph{Oracle Planner}.

Consider the setting of a perfect transition model and a perfect language-conditioned mask segmentator. Under this oracle setup, candidate action sequences $a_{t:t+T-1}^{(j)}$ sampled during MPC are simulated directly within the underlying environment simulator instead of being rolled out through a learned transition model $p_\theta$. The resulting true future state is then mapped directly to its exact ground-truth object mask $M_{t+T}^{*(j)}$:
\begin{equation}
    C_{\text{oracle}}\left(a_{t:t+T-1}^{(j)}\right) = C\left(M_{t+T}^{*(j)}, M_g\right),
\end{equation}
where $C(\cdot, \cdot)$ is the general trajectory cost function (instantiated via gIoU in Eq.~\ref{eq:giou-cost}). This oracle formulation establishes an empirical reference for zero-order trajectory optimization guided by destination masks. Comparing learned predictive models against this setup under identical search budgets allows us to assess the extent to which downstream performance is governed by learned dynamics and mask quality versus broader factors inherent to the planning problem itself.

\paragraph{\ours}
\label{sec:sam_wm}

We instantiate the general mask-based framework via \ours, leveraging the dense visual representations and promptable decoding capabilities of Segment Anything 3 (SAM3)~\citep{carion2025sam3}. We specifically choose SAM3 because, in addition to being a strong foundation model for visual segmentation, its mask decoder operates solely on the final dense feature maps without requiring skip connections or intermediate backbone features. This design is critical for our predictive setting, as the transition model only needs to forecast a single feature representation rather than multiple intermediate layer activations %, as illustrated in Figure~\ref{fig:arch}.

For the visual encoder $\operatorname{enc}_{\phi}$, we use the frozen SAM3 image backbone to project raw observations $o_t$ into dense spatial token grids $f_t \in \mathbb{R}^{N \times E}$ without task-specific fine-tuning. The action-conditioned transition model $p_{\theta}$ is parameterized as a decoder-only Vision Transformer that unrolls these feature maps autoregressively using causal attention, fusing projected action vectors directly into the transformer blocks. Following the training protocol described in Section~\ref{sec:training_objective}, the transition model is optimized purely on feature prediction errors via teacher forcing, bypassing pixel-level reconstruction and decoder forward passes during training.

At inference time, the target mask is extracted from the predicted terminal representation $\hat{f}_{t+T}$ using the frozen SAM3 mask decoder $\operatorname{dec}_{\psi}$ conditioned on the text prompt $l$. The decoder produces candidate probability maps alongside predicted confidence scores; we retain candidates above confidence threshold $\delta_{\text{conf}}$, binarize them at threshold $\delta_{\text{mask}}$, and take their pixel-wise union to yield the final predicted mask $\hat{M}_{t+T}$. This mask is then directly evaluated against the destination mask $M_g$ via the geometric cost in Eq.~\eqref{eq:giou-cost}.

% At inference time, target masks are extracted from predicted terminal representations $\hat{f}_{t+T}$ using the frozen SAM3 mask decoder $\operatorname{dec}_{\psi}$. Conditioned on a textual prompt embedding $e_l$ produced by the SAM3 text encoder from query $l$, the decoder outputs $K$ candidate probability maps along with their associated confidence scores, $\{(P^{(k)}_{t+T}, c^{(k)}_{t+T})\}_{k=1}^K = \operatorname{dec}_{\psi}(\hat{f}_{t+T}, e_l)$, where $P^{(k)}_{t+T} \in [0, 1]^{H_o \times W_o}$ and $c^{(k)}_{t+T} \in [0, 1]$. Each candidate map is binarized at threshold $\delta_{\text{mask}}$, filtered by confidence threshold $\delta_{\text{conf}}$, and combined via a pixel-wise logical OR across all qualifying candidates:
% \begin{equation}
%     \hat{M}_{t+T}(u, v) = \bigvee_{k: c^{(k)}_{t+T} \ge \delta_{\text{conf}}} \mathbb{I}\left[P^{(k)}_{t+T}(u, v) \ge \delta_{\text{mask}}\right].
%     \label{eq:mask-merge}
% \end{equation}
% The resulting binary mask $\hat{M}_{t+T}$ directly supplies the spatial footprint evaluated against destination mask $M_g$ via the geometric cost in Eq.~\eqref{eq:giou-cost}.

\paragraph{Baselines}
\label{sec:baselines}
We compare \ours against two families of methods: (i) feature-space JEPA world models (DINO-WM~\citep{zhou2024dinowm}, PLDM~\citep{sobal2025pldm}, and LeWM~\citep{maes2026lewm}), which optimize actions via latent MPC; and (ii) goal-conditioned policy and offline RL methods (GCBC~\citep{ghosh2019learning}, GCIQL~\citep{kostrikov2021offline}, and GCIVL~\citep{park2025ogbench}), which condition actor-critic networks on DINOv2 goal embeddings (see Appendix~\ref{appendix:baselines}).

Both baseline families operate under additional assumptions with respect to our framework: at test time, they require complete, photorealistic goal images capturing full appearance. Goal-conditioned RL methods have the further advantage of explicit goal-directed trajectory supervision during training, making them dependent on structured demonstrations. In contrast, predictive world models, both standard JEPAs and \ours, 
remain task-agnostic during training, learning dynamics solely from unannotated transitions. Because these methods rely on a much richer goal specification, they serve as reference points rather than directly equivalent comparisons.

To establish direct mask-based comparisons, we adapt DINO-WM and the goal-conditioned policy suite by feeding them binary destination canvases encoded via DINOv2. End-to-end JEPAs (PLDM, LeWM) cannot be adapted because their task-specialized encoders collapse on synthetic binary inputs (Appendix~\ref{sec:end_to_end_jepa_masks}). While synthetic masks cause an out-of-distribution shift for DINOv2 and lack language grounding to disambiguate identical geometries (\textit{e.g.}, a rubber ball vs.\ a plastic ball), these baselines probe whether standard frameworks can handle mask goals directly or if dedicated promptable segmentation models and geometric costs are necessary. Finally, we report a random-action policy to measure baseline task difficulty.

\subsubsection{Model Configurations}
Our visual processing relies on the frozen SAM3 backbone operating on input frames at $224 \times 224$ resolution (matching the input resolution used by all image-based baselines). Across both \ours and the JEPA baselines, the action-conditioned predictor uses an identical architecture: a standard Transformer network consisting of 6 layers and 16 attention heads, totaling approximately 10M parameters. We apply a dropout rate of 0.1 across the transition layers. Robotic actions are mapped to the latent space via a Multi-Layer Perceptron (MLP) and integrated dynamically into the transformer blocks using Adaptive Layer Normalization (AdaLN), with modulation parameters initialized to zero to stabilize early gradient updates. The history context window $H$ is set to 3 frames for the spatially complex Push-T, OGBench-Cube, and Reacher environments, and reduced to 1 frame for the simpler Two-Room navigation layout.

To calibrate the mask decoding hyperparameters, we tune the pixel-wise mask threshold $\delta_{\text{mask}}$ and candidate confidence threshold $\delta_{\text{conf}}$ independently for each environment on a held-out validation set of 500 episodes (evaluating one frame per episode at $t=0$). Specifically, we perform a 2D grid search with a step size of $0.02$ to identify the pair $(\delta_{\text{conf}}, \delta_{\text{mask}})$ that maximizes the mean Intersection over Union (mIoU) against ground-truth object segmentations; the resulting optimal thresholds are reported in Appendix~\ref{sec:hyperparameters_thresholds}.

\subsubsection{Training Setup}
The transition model is trained entirely offline using teacher forcing on sequence slices extracted from unannotated behavioral trajectories provided by \citet{maes2026lewm}. Training is optimized using the Adam optimizer with a batch size of 128 and a learning rate of $10^{-2}$. Trajectories are sampled as sub-trajectories containing 4 consecutive frames and 4 blocks of actions. Following the frame-skip strategy outlined in \citet{maes2026lewm} and \citet{zhou2024dinowm}, we group 5 consecutive environment steps into a single action block, accelerating the temporal lookahead capacity of the predictor. Each world model is trained for 10 epochs on its respective offline dataset.

\subsubsection{Planning Solver Configuration}
% During deployment, online planning is guided by the Cross-Entropy Method \citep{maes2026lewm}. At every environment execution step, the CEM solver samples 300 candidate action sequences from a time-correlated Gaussian distribution. The sampling distribution is refined over a maximum of 30 optimization iterations for the Push-T task, and 10 iterations for the remaining suites. At each refinement step, the top 30 best-performing action sequences (elites) are selected based on the lowest calculated planning cost to compute the mean and variance parameters for the next iteration's sampling distribution. The planning horizon $T$ is restricted to 5 steps, which translates to a 25-timestep physical lookahead window due to our 5-frame-skipping configuration. We enforce a receding-horizon Model Predictive Control protocol where the agent executes only the first step of the optimized plan before replanning from a refreshed visual state observation.
During deployment, online planning is guided by the Cross-Entropy Method~\citep{maes2026lewm} within a receding-horizon framework. At each step, CEM samples 300 action sequences from a time-correlated Gaussian distribution and iteratively refines them, using 30 iterations for Push-T and 10 for the remaining environments, by updating distribution parameters from the top 30 elite candidates. Planning uses a horizon of $T=5$ steps (a 25-timestep physical lookahead via 5-frame action skipping), with the agent executing only the first action before replanning from the updated visual state.

\subsection{Evaluation Protocol}
\label{sec:evaluation}

We evaluate all planning methods using empirical task success rate, averaged over three independent training seeds across 50 fixed evaluation episodes (for the random policy and Oracle Planner, results are averaged over three execution seeds) with identical initial states and goals. An episode succeeds when the environment satisfies predefined geometric tolerances. For \text{Reacher}, \text{Push-T}, and \text{OGBench-Cube}, goals are sampled with a 25-step offset and executed within a 50-step budget. In \text{Two-Room}, standard short horizons cause performance to saturate near $100\%$ (Appendix~\ref{appendix:tworoom_short}); we therefore evaluate over a longer horizon with a 100-step goal offset and a 150-step budget to expose meaningful representational differences, reproducing all baseline results directly rather than taking them from \citet{maes2026lewm}, unlike the other environments. While goal-image baselines receive full visual goal scenes at test time, \ours and mask-based baselines receive only a binary spatial mask, with \ours additionally ingesting a text query to specify target identity. Detailed benchmark specifications are provided in Appendix~\ref{appendix:envs}.

\newcommand{\worse}{\textbf{\textcolor{red}{$^{\downarrow}$}}}

\begin{table}[!ht]
  \caption{\textbf{Comparison against JEPA world models.} Success rates across the four evaluation environments. Goal-image methods receive complete images of the desired final scene and use a richer goal specification. Red down arrows (\worse) denote goal-image methods that achieve equal or worse performance compared to \ours (mask-based). Bold values indicate the best performance among methods using mask-based goals.}
  \label{tab:success_rate_jepa}
  \centering
  \small
  \setlength{\tabcolsep}{.45em}
  \resizebox{\linewidth}{!}{
  \begin{tabular}{l c c c c c}
    \toprule
    Model & Goal Type & Two-Room* & Reacher & Push-T & Cube \\
    \midrule
    Random & -- & $0 \pm 0$ & $10 \pm 5$ & $2 \pm 2$ & $48 \pm 3$ \\
    % \rowcolor{OracleColor}
    Oracle   & Masks & 74 $\pm$ 2 & 62 $\pm$ 1 & 84 $\pm$ 2 & 66 $\pm$ 2 \\
    \midrule
    DINO-WM & Image & $63 \pm 1$ \worse & $79 \pm 6$ & $74 \pm 4$ \worse & $86 \pm 5$ \\
    LeWM    & Image & $16 \pm 2$ \worse & $86 \pm 5$ & $96 \pm 3$         & $74 \pm 3$ \\
    PLDM    & Image & $51 \pm 2$ \worse & $78 \pm 6$ & $78 \pm 5$ \worse & $65 \pm 3$ \\
    \midrule
    DINO-WM & Masks & $45 \pm 2$          & $22 \pm 5$          & $19 \pm 1$          & $42 \pm 2$ \\
    \rowcolor{OurColor}
    \ours              & Masks & \textbf{74 $\pm$ 2} & \textbf{61 $\pm$ 2} & \textbf{83 $\pm$ 2} & \textbf{64 $\pm$ 2} \\
    \bottomrule
    \multicolumn{6}{@{}l}{\footnotesize $^*$Reproduced by us; all other baseline results are taken from \citet{maes2026lewm}.}
  \end{tabular}
  }
\end{table}

\begin{table}[!ht]
  \caption{\textbf{Comparison against goal-conditioned policy and offline RL methods.} Success rates across the three evaluation environments. Goal-image methods receive complete images of the desired final scene and use a richer goal specification. Red down arrows (\worse) denote goal-image methods that achieve equal or worse performance compared to \ours (mask-based). Bold values indicate the best performance among methods using mask-based goals.}
  \label{tab:success_rate_rl}
  \centering
  \small
  \resizebox{\linewidth}{!}{
  \setlength{\tabcolsep}{.45em}
  \begin{tabular}{l c c c c}
    \toprule
    Model & Goal Type & Two-Room* & Push-T & Cube \\
    \midrule
    Random & -- & $0 \pm 0$ & $2 \pm 2$ & $48 \pm 3$ \\
    % \rowcolor{OracleColor}
    Oracle   & Masks & 74 $\pm$ 2 & 84 $\pm$ 2 & 66 $\pm$ 2 \\
    \midrule
    GCBC  & Image & $100 \pm 0$ & $75 \pm 3$ \worse & $84 \pm 3$ \\
    GCIQL & Image & $91 \pm 2$  & $20 \pm 4$ \worse & $64 \pm 0$ \worse \\
    GCIVL & Image & $100 \pm 0$ & $33 \pm 4$ \worse & $56 \pm 2$ \worse \\
    \midrule
    GCBC  & Masks & $43 \pm 1$          & $59 \pm 1$          & \textbf{76 $\pm$ 2} \\
    GCIQL & Masks & $42 \pm 7$          & $34 \pm 0$          & $67 \pm 5$ \\
    GCIVL & Masks & $44 \pm 0$          & $22 \pm 6$          & $63 \pm 1$ \\
    \rowcolor{OurColor}
    \ours            & Masks & \textbf{74 $\pm$ 2} & \textbf{83 $\pm$ 2} & 64 $\pm$ 2 \\

    \bottomrule
    \multicolumn{5}{@{}l}{\footnotesize $^*$Reproduced by us; all other baseline results are taken from \citet{maes2026lewm}.}
  \end{tabular}
  }
\end{table}

\begin{figure*}[t]
    \centering
    \setlength{\tabcolsep}{1pt} % Minimal horizontal space between frame images
    \renewcommand{\arraystretch}{0.5} % Adjust vertical padding between rows

    % ==========================================
    % 1. Push-T Qualitative Comparison
    % ==========================================
    \begin{subtable}{\textwidth}
        \centering
        % \caption*{\small \textbf{(a) Push-T}: \ours Agent Execution vs. Ground-Truth Dataset Trajectory}
        \vspace{-2mm}
        \begin{tabular}{c cccccccccc}
            \rotatebox{90}{\scriptsize \textbf{Agent}} &
            \includegraphics[width=0.091\textwidth]{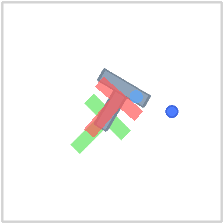} &
            \includegraphics[width=0.091\textwidth]{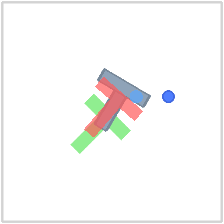} &
            \includegraphics[width=0.091\textwidth]{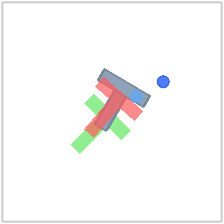} &
            \includegraphics[width=0.091\textwidth]{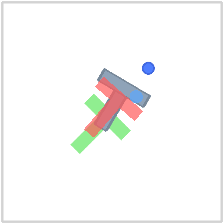} &
            \includegraphics[width=0.091\textwidth]{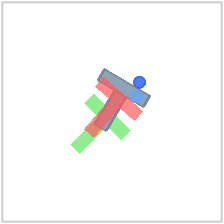} &
            \includegraphics[width=0.091\textwidth]{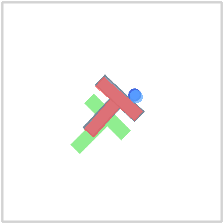} &
            \includegraphics[width=0.091\textwidth]{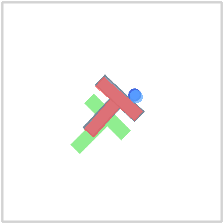} &
            \includegraphics[width=0.091\textwidth]{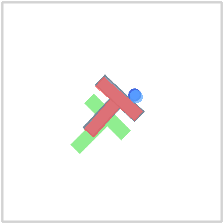} &
            \includegraphics[width=0.091\textwidth]{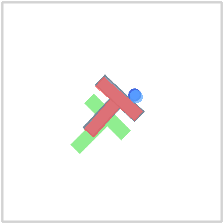} &
            \includegraphics[width=0.091\textwidth]{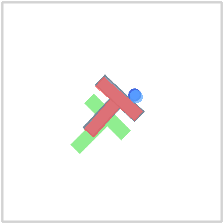} \\
            % \rotatebox{90}{\scriptsize \textbf{Dataset}} &
            % \includegraphics[width=0.091\textwidth]{imgs/frame_qualitatives/sam3_pusht/dataset0.png} &
            % \includegraphics[width=0.091\textwidth]{imgs/frame_qualitatives/sam3_pusht/dataset1.png} &
            % \includegraphics[width=0.091\textwidth]{imgs/frame_qualitatives/sam3_pusht/dataset2.png} &
            % \includegraphics[width=0.091\textwidth]{imgs/frame_qualitatives/sam3_pusht/dataset3.png} &
            % \includegraphics[width=0.091\textwidth]{imgs/frame_qualitatives/sam3_pusht/dataset4.png} &
            % \includegraphics[width=0.091\textwidth]{imgs/frame_qualitatives/sam3_pusht/dataset5.png} &
            % \includegraphics[width=0.091\textwidth]{imgs/frame_qualitatives/sam3_pusht/dataset6.png} &
            % \includegraphics[width=0.091\textwidth]{imgs/frame_qualitatives/sam3_pusht/dataset7.png} &
            % \includegraphics[width=0.091\textwidth]{imgs/frame_qualitatives/sam3_pusht/dataset8.png} &
            % \includegraphics[width=0.091\textwidth]{imgs/frame_qualitatives/sam3_pusht/dataset9.png}
        \end{tabular}
    \end{subtable}

    \vspace{2mm} % Vertical separation between environments

    % ==========================================
    % 2. OGBench-Cube Qualitative Comparison
    % ==========================================
    \begin{subtable}{\textwidth}
        \centering
        % \caption*{\small \textbf{(b) OGBench-Cube}: \ours Agent Execution vs. Ground-Truth Dataset Trajectory}
        \vspace{-2mm}
        \begin{tabular}{c cccccccccc}
            \rotatebox{90}{\scriptsize \textbf{Agent}} &
            \includegraphics[width=0.091\textwidth]{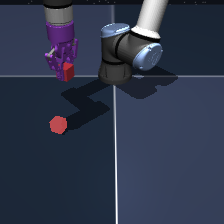} &
            \includegraphics[width=0.091\textwidth]{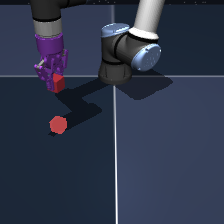} &
            \includegraphics[width=0.091\textwidth]{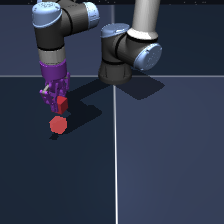} &
            \includegraphics[width=0.091\textwidth]{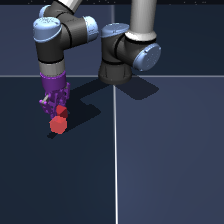} &
            \includegraphics[width=0.091\textwidth]{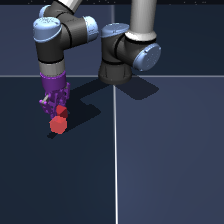} &
            \includegraphics[width=0.091\textwidth]{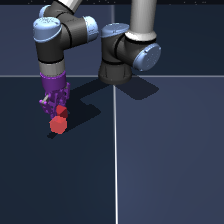} &
            \includegraphics[width=0.091\textwidth]{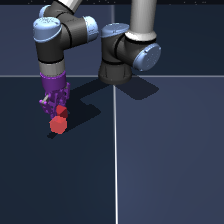} &
            \includegraphics[width=0.091\textwidth]{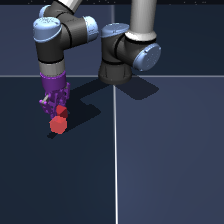} &
            \includegraphics[width=0.091\textwidth]{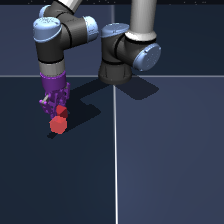} &
            \includegraphics[width=0.091\textwidth]{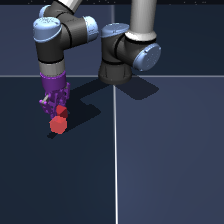} \\
            % \rotatebox{90}{\scriptsize \textbf{Dataset}} &
            % \includegraphics[width=0.091\textwidth]{imgs/frame_qualitatives/sam3_cube/dataset0.png} &
            % \includegraphics[width=0.091\textwidth]{imgs/frame_qualitatives/sam3_cube/dataset1.png} &
            % \includegraphics[width=0.091\textwidth]{imgs/frame_qualitatives/sam3_cube/dataset2.png} &
            % \includegraphics[width=0.091\textwidth]{imgs/frame_qualitatives/sam3_cube/dataset3.png} &
            % \includegraphics[width=0.091\textwidth]{imgs/frame_qualitatives/sam3_cube/dataset4.png} &
            % \includegraphics[width=0.091\textwidth]{imgs/frame_qualitatives/sam3_cube/dataset5.png} &
            % \includegraphics[width=0.091\textwidth]{imgs/frame_qualitatives/sam3_cube/dataset6.png} &
            % \includegraphics[width=0.091\textwidth]{imgs/frame_qualitatives/sam3_cube/dataset7.png} &
            % \includegraphics[width=0.091\textwidth]{imgs/frame_qualitatives/sam3_cube/dataset8.png} &
            % \includegraphics[width=0.091\textwidth]{imgs/frame_qualitatives/sam3_cube/dataset9.png}
        \end{tabular}
    \end{subtable}

    \vspace{2mm}

    % ==========================================
    % 3. Reacher Qualitative Comparison
    % ==========================================
    \begin{subtable}{\textwidth}
        \centering
        % \caption*{\small \textbf{(c) Reacher}: \ours Agent Execution vs. Ground-Truth Dataset Trajectory}
        \vspace{-2mm}
        \begin{tabular}{c cccccccccc}
            \rotatebox{90}{\scriptsize \textbf{Agent}} &
            \includegraphics[width=0.091\textwidth]{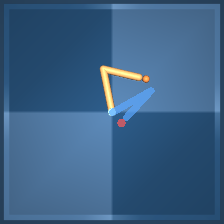} &
            \includegraphics[width=0.091\textwidth]{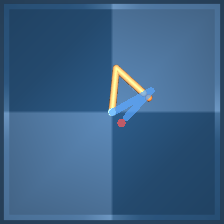} &
            \includegraphics[width=0.091\textwidth]{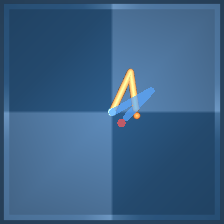} &
            \includegraphics[width=0.091\textwidth]{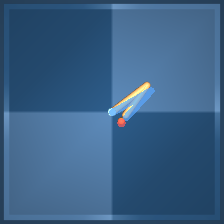} &
            \includegraphics[width=0.091\textwidth]{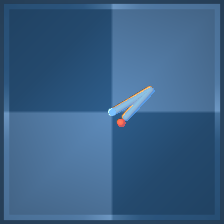} &
            \includegraphics[width=0.091\textwidth]{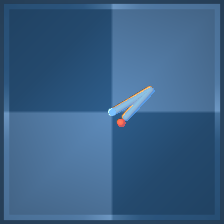} &
            \includegraphics[width=0.091\textwidth]{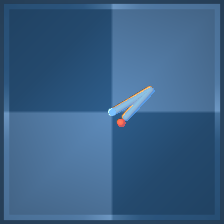} &
            \includegraphics[width=0.091\textwidth]{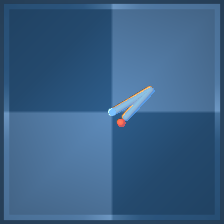} &
            \includegraphics[width=0.091\textwidth]{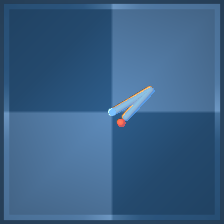} &
            \includegraphics[width=0.091\textwidth]{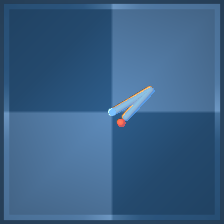} \\
            % \rotatebox{90}{\scriptsize \textbf{Dataset}} &
            % \includegraphics[width=0.091\textwidth]{imgs/frame_qualitatives/sam3_reacher/dataset0.png} &
            % \includegraphics[width=0.091\textwidth]{imgs/frame_qualitatives/sam3_reacher/dataset1.png} &
            % \includegraphics[width=0.091\textwidth]{imgs/frame_qualitatives/sam3_reacher/dataset2.png} &
            % \includegraphics[width=0.091\textwidth]{imgs/frame_qualitatives/sam3_reacher/dataset3.png} &
            % \includegraphics[width=0.091\textwidth]{imgs/frame_qualitatives/sam3_reacher/dataset4.png} &
            % \includegraphics[width=0.091\textwidth]{imgs/frame_qualitatives/sam3_reacher/dataset5.png} &
            % \includegraphics[width=0.091\textwidth]{imgs/frame_qualitatives/sam3_reacher/dataset6.png} &
            % \includegraphics[width=0.091\textwidth]{imgs/frame_qualitatives/sam3_reacher/dataset7.png} &
            % \includegraphics[width=0.091\textwidth]{imgs/frame_qualitatives/sam3_reacher/dataset8.png} &
            % \includegraphics[width=0.091\textwidth]{imgs/frame_qualitatives/sam3_reacher/dataset9.png}
        \end{tabular}
    \end{subtable}

    \vspace{2mm}

    % ==========================================
    % 4. Two-Room Qualitative Comparison
    % ==========================================
    \begin{subtable}{\textwidth}
        \centering
        % \caption*{\small \textbf{(d) Two-Room}: \ours Agent Execution vs. Ground-Truth Dataset Trajectory}
        \vspace{-2mm}
        \begin{tabular}{c cccccccccc}
            \rotatebox{90}{\scriptsize \textbf{Agent}} &
            \includegraphics[width=0.091\textwidth]{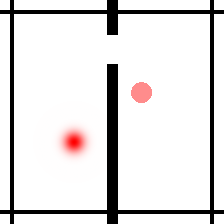} &
            \includegraphics[width=0.091\textwidth]{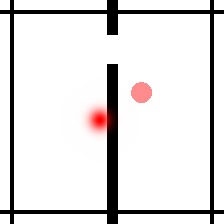} &
            \includegraphics[width=0.091\textwidth]{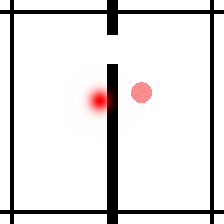} &
            \includegraphics[width=0.091\textwidth]{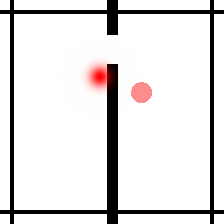} &
            \includegraphics[width=0.091\textwidth]{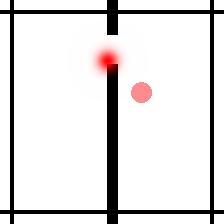} &
            \includegraphics[width=0.091\textwidth]{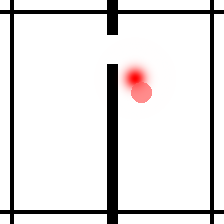} &
            \includegraphics[width=0.091\textwidth]{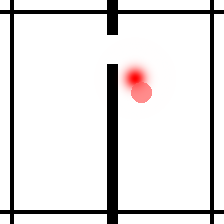} &
            \includegraphics[width=0.091\textwidth]{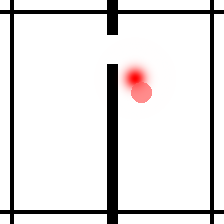} &
            \includegraphics[width=0.091\textwidth]{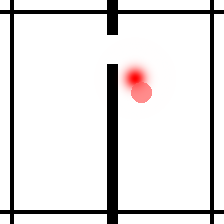} &
            \includegraphics[width=0.091\textwidth]{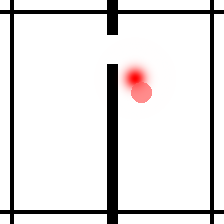} \\
            % \rotatebox{90}{\scriptsize \textbf{Dataset}} &
            % \includegraphics[width=0.091\textwidth]{imgs/frame_qualitatives/sam3_tworoom/dataset0.png} &
            % \includegraphics[width=0.091\textwidth]{imgs/frame_qualitatives/sam3_tworoom/dataset1.png} &
            % \includegraphics[width=0.091\textwidth]{imgs/frame_qualitatives/sam3_tworoom/dataset2.png} &
            % \includegraphics[width=0.091\textwidth]{imgs/frame_qualitatives/sam3_tworoom/dataset3.png} &
            % \includegraphics[width=0.091\textwidth]{imgs/frame_qualitatives/sam3_tworoom/dataset4.png} &
            % \includegraphics[width=0.091\textwidth]{imgs/frame_qualitatives/sam3_tworoom/dataset5.png} &
            % \includegraphics[width=0.091\textwidth]{imgs/frame_qualitatives/sam3_tworoom/dataset6.png} &
            % \includegraphics[width=0.091\textwidth]{imgs/frame_qualitatives/sam3_tworoom/dataset7.png} &
            % \includegraphics[width=0.091\textwidth]{imgs/frame_qualitatives/sam3_tworoom/dataset8.png} &
            % \includegraphics[width=0.091\textwidth]{imgs/frame_qualitatives/sam3_tworoom/dataset9.png}
        \end{tabular}
    \end{subtable}

    \vspace{1mm}
    \caption{Qualitative online trajectories executed by the \ours{} MPC planner across all four evaluation benchmarks. Frames are subsampled every 5 timesteps for \text{Push-T}, \text{OGBench-Cube}, and \text{Reacher}, and every 15 timesteps for \text{Two-Room}.}
    \label{fig:qualitative_rollouts}
\end{figure*}

\subsection{Results}
\label{sec:results}

% We report the task success rates across all four evaluation suites in Table~\ref{tab:success_rate_comparison}. Our empirical findings demonstrate that \ours introduces a viable and highly robust alternative to traditional visual goal matching, achieving strong performance metrics across multi-stage manipulation and navigation environments without ever relying on a pixel-perfect target observation at deployment time.
%We report the empirical task success rates across all four evaluation benchmarks, averaged over three independent training seeds on 50 fixed evaluation episodes per seed (for the random policy and Oracle Planner, results are averaged over three execution seeds). The following subsections discuss the results in detail.
% Overall, our findings demonstrate that \ours offers a viable and practical alternative to conventional goal-image matching: by optimizing language-grounded geometric costs in segmentation feature space, \ours outperforms naive mask baselines and remains competitive with models that rely on privileged, pixel-perfect RGB targets.

\subsubsection{Comparison Against JEPA World Models}
\label{sec:jepa_comparison}

We report the comparison between \ours and predictive Joint-Embedding Predictive Architecture (JEPA) world models in Table~\ref{tab:success_rate_jepa}.

\paragraph{Oracle Planner.} First, results from the mask-based Oracle Planner confirm that planning directly toward spatial destination masks is a viable and often superior alternative to privileged image-based planning, despite relying on strictly less information. On long-horizon tasks such as Two-Room, the Oracle Planner establishes a new state of the art ($74\%$, surpassing LeWM at $16\%$, PLDM at $51\%$, and DINO-WM at $63\%$), where latent feature matching flattens into uninformative regions when the target is distant, whereas our distance-aware gIoU cost provides an informative optimization landscape throughout the rollout.
Conversely, the lower ceiling on OGBench-Cube ($66\%$) indicates that planar 2D mask projections may lose depth information in 3D manipulation, suggesting that extending geometric cost formulations to full 3D representations could further elevate performance.
Second, generic latent world models adapted to our setting (\emph{DINO-WM} using masks as goals instead of images) collapse across all environments (only $19\%$ on Push-T and $22\%$ on Reacher), supporting that existing predictive architectures cannot natively support non-image goals. %mask-based planning without dedicated segmentation components and geometric functions. 
% \paragraph{\ours{}.} Finally, powered by SAM3 representations, \ours nearly matches the Oracle Planner across all benchmarks (within $1\text{--}2\%$), reaching $83\%$ on Push-T and $74\%$ on Two-Room. This close parity indicates that our mask-based paradigm is fundamentally robust and confirms that SAM3 feature maps preserve the necessary spatial structure to support both accurate forward dynamics forecasting and reliable mask decoding.
\paragraph{\ours{}.} Finally, powered by SAM3 representations, \ours nearly matches the Oracle Planner across all benchmarks (within $1\text{--}2\%$), reaching $74\%$ on Two-Room and $83\%$ on Push-T. Notably, on Two-Room, \ours outperforms every goal-image baseline, while on Push-T it ranks second only to LeWM despite relying on strictly less visual information at test time. While decoded masks over extended rollouts may not be geometrically perfect (see Appendix \ref{sec:rollout_miou} for an in-depth analysis of predicted mask quality), within the local MPC lookahead horizon they supply sufficiently rich optimization signals to drive effective trajectory search, explaining the close parity to the ideal oracle setting. This confirms that our mask-based paradigm is robust and that SAM3 feature maps preserve the necessary spatial structure to support both accurate forward dynamics forecasting and reliable promptable mask decoding.

\subsubsection{Comparison Against Goal-Conditioned and Offline RL Methods}
\label{sec:rl_comparison}

Table~\ref{tab:success_rate_rl} compares \ours with goal-conditioned policy and offline RL approaches. Under full-image goals, methods such as GCBC, GCIQL, and GCIVL achieve high success on Two-Room ($91\%\text{--}100\%$) and OGBench-Cube ($56\%\text{--}84\%$), benefiting from explicit goal-directed trajectory supervision during offline training. However, when restricted to destination masks, these policy architectures degrade sharply: GCBC falls from $100\%$ to $43\%$ on Two-Room and from $75\%$ to $59\%$ on Push-T, while GCIQL and GCIVL achieve at most $34\%$ and $22\%$ on Push-T. Lacking an explicit transition model and geometric spatial reasoning, standard actor-critic networks struggle to generalize when conditioned on abstract binary canvas inputs. In contrast, by decoupling dynamics modeling in feature space from geometric trajectory optimization via gIoU, \ours substantially outperforms all mask-adapted policy baselines on complex multi-stage tasks (e.g., $83\%$ vs.\ $59\%$ on Push-T and $74\%$ vs.\ $44\%$ on Two-Room).%, demonstrating the clear advantage of model-based geometric planning over reactive goal conditioning.

\subsection{Ablation Studies}
\label{sec:ablations}

In this section, we isolate and analyze the two core pillars of our framework: (i) the geometric trajectory cost formulation, evaluated via the Oracle Planner, and (ii) the visual backbone representation, comparing SAM3 against DINOv2 under both image- and mask-based planning paradigms.

\subsubsection{Impact of Geometric Cost Function}
\label{sec:ablation_cost}

To assess how different geometric objectives guide trajectory optimization under Model Predictive Control, we evaluate the cost functions defined in Section~\ref{sec:trajectory_optimization} within CEM while holding all dynamics and task setups fixed. Because these objectives are evaluated using the Oracle Planner, this comparison isolates the pure optimization landscape of each cost function independent of rollout prediction error.

\begin{table}[!ht]
  \caption{\textbf{Ablation on mask planning cost functions.} Planning success rates (\%) across different optimization objectives evaluated using the Oracle Planner.}
  \label{tab:cost_functions}
  \centering
  \small
  \resizebox{\linewidth}{!}{
  \setlength{\tabcolsep}{.5em}
  \begin{tabular}{l c c c c c}
    \toprule
    Cost Function & Goal & Two-Room & Reacher & Push-T & Cube \\
    \midrule
    MSE          & Masks & $7 \pm 1$          & $32 \pm 4$          & $12 \pm 2$          & $52 \pm 1$ \\
    IoU          & Masks & $22 \pm 0$         & \textbf{68 $\pm$ 0} & $52 \pm 0$          & $63 \pm 2$ \\
    \rowcolor{OurColor}
    gIoU         & Masks & \textbf{74 $\pm$ 2} & $62 \pm 1$          & \textbf{84 $\pm$ 2} & \textbf{66 $\pm$ 2} \\
    \bottomrule
  \end{tabular}
  }
\end{table}

As shown in Table~\ref{tab:cost_functions}, the results highlight the critical role of non-local geometric gradients across different task regimes. Across long-horizon and contact-rich manipulation tasks, such as Two-Room ($74\%$ for gIoU vs.\ $22\%$ for IoU and $7\%$ for MSE) and Push-T ($84\%$ vs.\ $52\%$ and $12\%$), gIoU provides a decisive advantage. In these settings, candidate action sequences frequently yield zero physical overlap with the target footprint, causing standard IoU to flatten into an uninformative plateau ($C=1$). Meanwhile, pixel MSE collapses almost entirely: on a $224 \times 224$ canvas, localized object masks occupy only a small fraction of the area, leaving MSE heavily dominated by matching background zeros and providing negligible signal toward spatial alignment. In contrast, the convex hull term in gIoU explicitly penalizes empty space between disjoint masks, delivering a continuous, distance-aware signal that reliably guides CEM toward the target.

The only environment where standard IoU achieves higher performance is Reacher ($68\%$ vs.\ $62\%$ for gIoU, while MSE reaches only $32\%$). Because the robotic arm operates in constant spatial proximity to its workspace, zero-overlap plateaus are rare; instead, the task demands fine alignment of thin robotic links where the exact overlap rewarded by IoU offers a sharper objective than the broader convex hull penalty of gIoU. Nonetheless, gIoU remains the most effective and versatile cost function overall, excelling across complex manipulation and long-range navigation where alternative mask metrics fail.

\subsubsection{Visual Backbone: SAM3 vs.\ DINOv2}
\label{sec:ablation_backbone}
To measure the potential of SAM3 representation in world modeling, we compare it to DINOv2.
%To isolate the visual representation from our mask planning objective,
We train an image-conditioned world model using SAM3 feature maps within the standard DINO-WM framework~\citep{zhou2024dinowm}, replacing DINOv2 while keeping the latent distance cost and full goal observations identical.

\begin{table}[!ht]
  \caption{\textbf{Ablation on feature representation and goal formulation.} Comparison of world model performance using DINOv2 versus SAM3 visual backbones under full image goals (latent feature distance cost) and our proposed mask-guided planning framework (gIoU cost). Last row represents our SAM-WM model.}
  \label{tab:sam3_vs_dinov2}
  \centering
  \small
  \setlength{\tabcolsep}{.5em}
  \begin{tabular}{l c c c c c}
    \toprule
    Backbone & Goal & Two-Room & Reacher & Push-T & Cube \\
    \midrule
    DINOv2       & Image & $63 \pm 1$          & \textbf{79 $\pm$ 6} & $74 \pm 4$          & \textbf{86 $\pm$ 5} \\
    SAM3         & Image & $34 \pm 2$          & $69 \pm 3$          & $66 \pm 3$          & $72 \pm 3$ \\
    \midrule
    \rowcolor{OurColor}
    SAM3         & Masks & \textbf{74 $\pm$ 2} & $61 \pm 2$          & \textbf{83 $\pm$ 2} & $64 \pm 2$ \\
    \bottomrule
  \end{tabular}
\end{table}

% These results show that segmentation features can reasonably model latent dynamics, while being slightly weaker than self-supervised features from DINOv2. When evaluated under full image goals via latent feature matching, DINOv2 consistently outperforms SAM3 across all tasks ($63\%$ vs.\ $34\%$ on Two-Room, $79\%$ vs.\ $69\%$ on Reacher, $74\%$ vs.\ $66\%$ on Push-T, and $86\%$ vs.\ $72\%$ on Cube). This highlights the strength of DINOv2's self-supervised pretraining: its dense, continuous patch representations not only provide smoother optimization landscapes for global scene correspondence, but are also better suited for latent transition forecasting than the mask-oriented features of SAM3.

Table~\ref{tab:sam3_vs_dinov2} shows that segmentation features can be used to model latent dynamics reasonably, despite being weaker (roughly 10\% lower success rate) than self-supervised features from DINOv2. 
Conversely, DINOv2 features cannot support mask-based planning in these environments, as extracting masks using open-vocabulary methods like Talk2DINO~\cite{barsellotti2025talking} leads to severe segmentation errors and planning failure (Appendix~\ref{sec:ablation_talk2dino}).
In contrast, SAM3 provides both predictable dynamics and reliable mask extraction, enabling our gIoU-guided planner to operate effectively. On structured geometric environments such as Two-Room and Push-T, \ours substantially outperforms both image-conditioned variants (exceeding DINOv2 image-planning by $+11\%$ and $+9\%$, respectively). Here, geometric mask alignment provides a more focused optimization signal than global latent matching, directly measuring task progress through spatial destination overlap. Conversely, image-based feature matching maintains an edge in domains where fine single-view masks face arm occlusions or thin-link segmentation noise.
\section{Conclusion}
\label{sec:conclusion}

In this work, we show that mask-based world model planning provides a practical alternative to conventional goal-image matching when paired with an appropriate geometric cost function. Our analysis shows that non-local objectives like gIoU supply the smooth, distance-aware signal to help effective trajectory optimization across long horizons. Building on this formulation, we introduce \ours, showing that the rich, promptable representations of a frozen SAM3 backbone can effectively model forward action-conditioned dynamics while natively supporting language-grounded mask decoding. Across four diverse navigation and manipulation environments, \ours closes the gap to an Oracle Planner (within $1\text{--}2\%$), decisively outperforms naive mask-adapted baselines, and rivals or exceeds privileged full-image world models on complex spatial tasks. These results confirm that promptable segmentation features serve as a robust substrate for world modeling without requiring pixel-perfect target scenes. 
%Future work includes extending this framework to real-world environments and automatically generating destination masks from high-level linguistic instructions.

% \paragraph{Limitations and Future Work.}
% Our framework presents a few natural trade-offs. Without a sufficiently long horizon, distance-aware objectives can become trapped in local minima when navigating around obstacles that exceed the rollout window. Furthermore, as seen on OGBench-Cube, purely 2D metrics can be suboptimal in 3D settings where depth and spatial orientation are critical. 
% In addition, this simpler goal format can slightly lower success rates on some tasks and increases computation due to repeated mask decoding.
% Destination masks serve as an initial step away from image goals, and promising future directions include extending the geometric objective to 3D, exploring direct text-conditioned latent goal generation, and accelerating inference towards real-time planning.
\paragraph{Limitations and Future Work.}
Our framework presents a few natural trade-offs. Without a sufficiently long horizon, distance-aware objectives can become trapped in local minima when navigating around obstacles that exceed the rollout window. Furthermore, as seen on OGBench-Cube, purely 2D metrics can be suboptimal in 3D settings where depth and spatial orientation are critical. Crucially, our system incurs substantial computational latency: unlike models operating over a single global [CLS] token, running the mask decoder requires forecasting full spatial patch token grids across all rollout candidates, compounded by repeated mask decodings at every iteration. Destination masks serve as an initial step away from image goals, and promising future directions include extending the geometric objective to 3D, exploring direct text-conditioned latent goal generation, and accelerating inference towards real-time planning.

\section*{LLM Usage Statement.} Large Language Models (LLMs) were used solely as assistive writing aids to refine text clarity, polish phrasing, and improve grammatical flow throughout this manuscript. They were not used to conduct research, formulate hypotheses, or generate scientific claims. All core concepts and empirical analyses were conceived and executed entirely by the authors, who assume full responsibility for all content and conclusions presented in this work.

{
    \small
    \bibliographystyle{ieeenat_fullname}
    \bibliography{main}
}

\appendix
\clearpage
\setcounter{page}{1}
%\maketitlesupplementary
\maketitlesupplementary

\section{Additional Experimental Results and Ablations}
\label{sec:additional_results}

In this section, we provide supplementary analyses and ablations to complement our primary findings. 
% We first examine the temporal fidelity of the transition model by assessing autoregressive feature drift and decoded mask accuracy over extended rollouts (\S\ref{sec:rollout_miou}), followed by an evaluation of saturation dynamics under short-horizon settings in Two-Room (\S\ref{appendix:tworoom_short}). Next, we ablate our multi-goal cost aggregation scheme, comparing area-weighted and uniform objectives across multi-entity tasks (\S\ref{sec:ablation_weighting}). We then evaluate the necessity of dedicated segmentation backbones by benchmarking SAM3 against Talk2DINO under resolution and domain shifts (\S\ref{sec:ablation_talk2dino}), investigate the impact of omitting low-level proprioceptive coordinates on visual planning robustness (\S\ref{tab:proprio_vs_noproprio}), and analyze the representational breakdown that occurs when adapting end-to-end trained JEPA architectures to artificial binary destination masks (\S\ref{sec:end_to_end_jepa_masks}).

\subsection{Long-Horizon Prediction Quality}
\label{sec:rollout_miou}

To evaluate transition model fidelity and quantify autoregressive drift in \ours, we assess the geometric accuracy of decoded masks over extended rollouts. Specifically, across 50 evaluation episodes per environment, we initialize the model from the ground-truth observation at $t = 0$ and unroll latent dynamics autoregressively conditioned on the executed ground-truth actions. At each step, we decode the target mask from the forecasted SAM3 feature maps and compute the Mean Intersection over Union (mIoU) against the ground-truth mask extracted from the real environment frame.

\begin{figure}[!h]
    \centering
    \includegraphics[width=\linewidth]{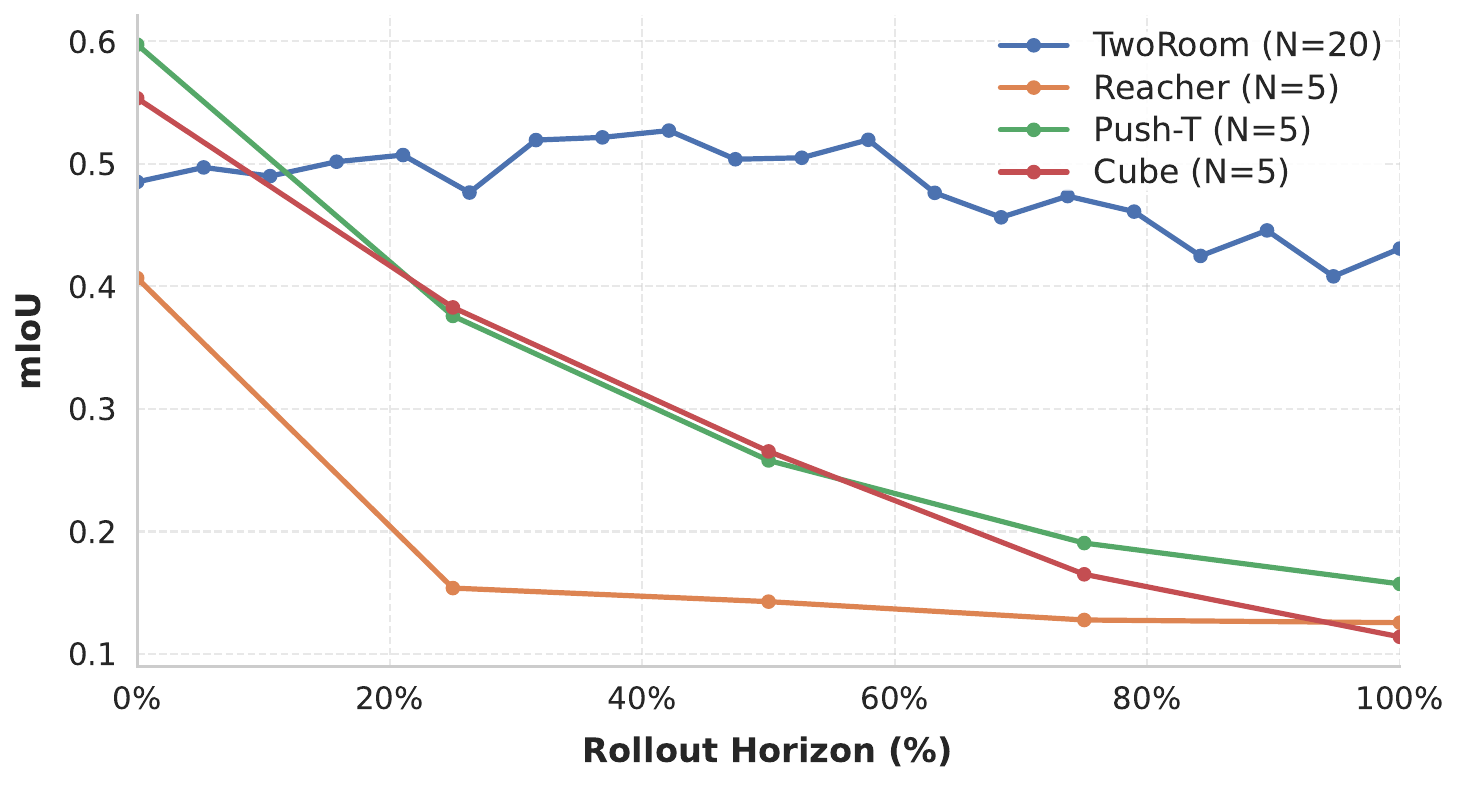}
    \caption{\textbf{Decoded mask fidelity over rollout horizon.} Decoded mask quality (mIoU) as a function of normalized rollout horizon across 50 test episodes per environment. Latent dynamics are unrolled autoregressively from the initial frame ($t=0$) conditioned on executed ground-truth actions, and decoded masks are compared against ground-truth segmentations extracted from the corresponding real visual frames.}
    \label{fig:miou_x_frame}
\end{figure}

As shown in Figure~\ref{fig:miou_x_frame}, the rate of drift closely reflects task dynamics. In \text{Two-Room}, where motion is linear and contact-free, decoded mask quality remains remarkably stable throughout the entire trajectory ($\text{mIoU} \approx 0.45$); this consistent geometric fidelity directly explains why \text{Two-Room} is the environment where \ours matches the oracle planner success rate. In contact-rich environments like \text{Push-T} and \text{OGBench-Cube}, mIoU declines smoothly as the horizon expands due to compounding errors in multi-body and 3D interactions. The steeper decay in \text{Reacher} stems primarily from rapid articulated motion under tight spatial tolerances, alongside a slight initial resolution gap on thin synthetic links.

Importantly, these findings demonstrate that while open-loop rollouts do not sustain high mIoU over extended horizons in complex domains, perfect long-range visual fidelity is not required for successful control. Within the local lookahead window of receding-horizon MPC, the forecasted masks supply an informative optimization signal that is sufficient to achieve downstream performance comparable to the perfect setting of an oracle planner.

\subsection{Two-Room Performance Under Short Horizons}
\label{appendix:tworoom_short}

In the original benchmark protocol~\citep{maes2026lewm}, \text{Two-Room} episodes are configured with a short goal offset of 25 steps and an evaluation budget of 50 steps. As shown in Table~\ref{tab:tworoom_short_horizon}, this setup causes nearly all goal-image baselines and our mask-guided planner to saturate at or near $100\%$ success. Even an unguided random policy achieves a non-trivial $26\%$ success rate due to the environment's compact workspace and low intrinsic dimensionality. This ceiling effect masks meaningful distinctions between representational paradigms, motivating the extended 100-step offset and 150-step budget adopted in our main evaluation to genuinely stress-test long-horizon spatial reasoning.

\begin{table}[!ht]
  \caption{\textbf{Two-Room success rates under the short-horizon setting} (goal offset of 25 steps, evaluation budget of 50 steps) across 3 seeds. Bold indicates the best result among mask-based planners.}
  \label{tab:tworoom_short_horizon}
  \centering
  \small
  \setlength{\tabcolsep}{.6em}
  \begin{tabular}{l c c c}
    \toprule
    % \textcolor{red}{\ding{55}} & \textcolor{ForestGreen}{\checkmark} & 
    Model & Goal Type & JEPA & Two-Room (Short) \\
    \midrule
    Random & -- & -- & $26 \pm 7$ \\
    Oracle & -- & -- & $100 \pm 0$ \\
    \midrule
    GCBC    & Image & \textcolor{red}{\ding{55}} & $100 \pm 0$ \\
    GCIQL   & Image & \textcolor{red}{\ding{55}} & $100 \pm 0$ \\
    GCIVL   & Image & \textcolor{red}{\ding{55}} & $100 \pm 0$ \\
    \hdashline
    DINO-WM & Image & \textcolor{ForestGreen}{\checkmark} & $100 \pm 0$ \\
    PLDM    & Image & \textcolor{ForestGreen}{\checkmark} & $97 \pm 1$ \\
    LeWM    & Image & \textcolor{ForestGreen}{\checkmark} & $87 \pm 5$ \\
    \midrule
    GCBC     & Masks & \textcolor{red}{\ding{55}} & 61 $\pm$ 2 \\
    GCIQL    & Masks & \textcolor{red}{\ding{55}} & 64 $\pm$ 3 \\
    GCIVL    & Masks & \textcolor{red}{\ding{55}} & 59 $\pm$ 2 \\
    \hdashline
    DINO-WM  & Masks & \textcolor{ForestGreen}{\checkmark} & $83 \pm 1$ \\
    \rowcolor{OurColor}
    \ours              & Masks & \textcolor{ForestGreen}{\checkmark} & \textbf{100 $\pm$ 0} \\
    \bottomrule
  \end{tabular}
\end{table}

\subsection{Multi-Goal Cost Weighting: Area-Weighted vs.\ Uniform}
\label{sec:ablation_weighting}

In multi-goal settings where the task specifies $M > 1$ simultaneous destination targets (\textit{e.g.}, simultaneously placing a robotic end-effector and one or more manipulated objects), candidate action sequences are evaluated by aggregating individual mask costs $\mathcal{C}_m(a_{t:t+T-1}^{(j)}) = 1 - \operatorname{gIoU}(\hat{M}_{t+T, m}^{(j)}, M_{g, m})$. Rather than treating each goal uniformly, we define the total trajectory cost as an area-weighted combination of individual penalties:
\begin{equation}
\begin{aligned}
    \mathcal{C}\left(a_{t:t+T-1}^{(j)}\right) &= \sum_{m=1}^M w_m \, \mathcal{C}_m\left(a_{t:t+T-1}^{(j)}\right), \\
    \text{with} \quad w_m &= \frac{|M_g^{(m)}|}{\sum_{i=1}^M |M_g^{(i)}|}.
\end{aligned}
\label{eq:area-weighted-cost}
\end{equation}

To evaluate how individual objectives should be aggregated in multi-goal settings ($M > 1$), we compare our normalized area-weighted scheme against uniform averaging ($w_m = 1/M$) on \text{Push-T} and \text{Reacher}.

\begin{table}[!ht]
  \caption{\textbf{Ablation on multi-goal cost aggregation.} Success rates across multi-target benchmarks under uniform averaging versus our proposed area-weighted scheme (Eq.~\ref{eq:area-weighted-cost}). Results report mean $\pm$ standard deviation across 3 seeds.}
  \label{tab:area_vs_uniform_weighting}
  \centering
  \small
  \setlength{\tabcolsep}{.75em}
  \begin{tabular}{l c c c c}
    \toprule
    Model & Cost weights & Goal Type & Push-T & Reacher \\
    \midrule
    \ours & Uniform & Masks & 79 $\pm$ 2 & 57 $\pm$ 7 \\
    \rowcolor{OurColor}
    \ours & Area & Masks & \textbf{83 $\pm$ 2} & \textbf{61 $\pm$ 2} \\
    \bottomrule
  \end{tabular}
\end{table}

As reported in Table~\ref{tab:area_vs_uniform_weighting}, area weighting consistently improves task success on both \text{Push-T} ($83\%$ vs.\ $79\%$) and \text{Reacher} ($61\%$ vs.\ $57\%$), while also markedly reducing variance across seeds on \text{Reacher}. This dynamic is particularly evident in \text{Push-T}: because the circular pusher is much smaller than the T-shaped block, its convex hull shrinks far more rapidly, causing its individual gIoU penalty to fluctuate steeply with small displacements. Under uniform weighting, the optimizer often prioritizes moving the pusher into its destination zone first, becoming stuck in a local minimum where the end-effector is correctly positioned but never applies additional pushes to transport the larger T-block. Scaling each objective by its relative mask area mitigates this imbalance, ensuring sustained optimization pressure on the manipulated object throughout the rollout.

\subsection{Talk2DINO vs. SAM3}
\label{sec:ablation_talk2dino}

To examine whether alternative open-vocabulary segmentation architectures can support our mask-based planning framework, we benchmark against Talk2DINO~\citep{barsellotti2025talking}. Talk2DINO aligns language and vision by projecting frozen CLIP text embeddings into the DINOv2 latent space via a lightweight projection network. 

To integrate Talk2DINO into our action-conditioned planning pipeline under an identical protocol, we adopt a frozen DINOv2 visual encoder (ViT-S/14, matching the setup of DINO-WM~\citep{zhou2024dinowm}). We train our autoregressive transition model $p_\theta$ to predict future DINOv2 spatial patch tokens conditioned on agent actions. During planning, mask decoding is performed by taking the candidate future patch tokens predicted by the world model and computing their spatial cosine similarity against the projected CLIP textual query embedding. The resulting patch-level similarity heatmaps are upsampled and thresholded to produce binary segmentation masks, which are then evaluated via our identical gIoU MPC objective.

\begin{table*}[!t]
  \caption{\textbf{Planning success with different segmentation backbones.} Comparison of closed-loop planning success rates when guiding MPC using masks derived from Talk2DINO versus SAM3 under the identical gIoU planning objective. Results report mean $\pm$ standard deviation across 3 seeds.}
  \label{tab:ovs_backbones}
  \centering
  \small
  \setlength{\tabcolsep}{.45em}
  \begin{tabular}{l c c c c c}
    \toprule
    Backbone & Goal Type & Two-Room & Reacher & Push-T & OGBench-Cube \\
    \midrule
    Talk2DINO    & Masks & 2 $\pm$ 0           & 8 $\pm$ 0           & 2 $\pm$ 2           & 49 $\pm$ 1 \\
    \rowcolor{OurColor}
    SAM3 (\ours) & Masks & \textbf{74 $\pm$ 2} & \textbf{61 $\pm$ 2} & \textbf{83 $\pm$ 2} & \textbf{64 $\pm$ 2} \\
    \bottomrule
  \end{tabular}
\end{table*}

\begin{table}[!t]
  \caption{\textbf{Initial segmentation quality ($t=0$).} Mean IoU (\%) computed on the initial ground-truth frame ($t=0$) against ground-truth object annotations across all benchmark suites.}
  \label{tab:miou_frame0}
  \centering
  \small
  \setlength{\tabcolsep}{1.1em}
  \begin{tabular}{lcc}
    \toprule
    Environment & Talk2DINO & SAM3 (\ours) \\
    \midrule
    Two-Room     & 0.7  & \textbf{48.6} \\
    Reacher      & 0.6  & \textbf{40.7} \\
    Push-T       & 1.4  & \textbf{59.8} \\
    OGBench-Cube & 0.5  & \textbf{55.4} \\
    \bottomrule
  \end{tabular}
\end{table}

As shown in Table~\ref{tab:ovs_backbones}, Talk2DINO struggles across all control tasks, collapsing to near-zero success in \text{Two-Room} ($2\%$), \text{Reacher} ($8\%$), and \text{Push-T} ($2\%$), and performing on par with an unguided random policy in \text{Cube} ($49\%$). 

The root cause of this failure lies in the severe perceptual degradation of patch-level similarity at control-compatible resolutions. To keep multi-step autoregressive rollouts computationally tractable during MPC sampling, visual encoders must process frames at $224 \times 224$ pixels (while Talk2DINO is trained at $448 \times 448$). With a patch size of $14$, this yields a coarse spatial grid of only $16 \times 16$ tokens, which lacks localized high-frequency spatial detail. Furthermore, while Talk2DINO is pretrained on natural scenes, our evaluation benchmarks feature synthetic, stylized simulation graphics with thin or low-contrast objects. 

This domain and resolution shift severely compromises mask decoding: as detailed in Table~\ref{tab:miou_frame0}, Talk2DINO achieves less than $1.5\%$ mIoU even on static, ground-truth visual frames ($t=0$). Without a discernible target mask at step zero, the MPC planner receives virtually no informative geometric signal, causing closed-loop execution to collapse. In contrast, SAM3's specialized promptable mask architecture maintains high segmentation fidelity ($40.7\%$--$59.8\%$ mIoU at $t=0$) even on downsampled synthetic frames, confirming that dedicated high-fidelity mask decoders are indispensable for mask-based visual world modeling.

\subsection{Impact of Proprioceptive State Encoding}
Table~\ref{tab:proprio_vs_noproprio} investigates the reliance of world models on explicit low-level state signals by ablating proprioceptive coordinate inputs, which are typically encoded and appended to the visual feature tokens prior to temporal rollout prediction.

\begin{table}[!ht]
  \caption{\textbf{Ablation on proprioceptive state inputs.} Planning success rates with and without explicit low-level proprioceptive coordinates across mask-based models.}
  \label{tab:proprio_vs_noproprio}
  \centering
  \small
  \setlength{\tabcolsep}{.28em}
  %\resizebox{0.8\textwidth}{!}{%
  \begin{tabular}{l c c c c}
    \toprule
    Model & Proprio & Goal Type & Two-Room &  Push-T \\
    \midrule
    
    DINO-WM mask-based & \textcolor{ForestGreen}{\checkmark} & Masks &\textbf{75 $\pm$ 1} & 45 $\pm$ 2 \\
    \rowcolor{OurColor}
    \ours            & \textcolor{ForestGreen}{\checkmark} & Masks & 73 $\pm$ 2 &\textbf{ 85 $\pm$ 2} \\
    \midrule
    DINO-WM mask-based & \textcolor{red}{\ding{55}}          & Masks & 45 $\pm$ 2 & 19 $\pm$ 1 \\
    \rowcolor{OurColor}
    \ours            & \textcolor{red}{\ding{55}}          & Masks & \textbf{74 $\pm$ 2} & \textbf{83 $\pm$ 2} \\
    \bottomrule
  \end{tabular}
  %}
\end{table}

The results reveal a stark contrast in architectural dependencies. DINO-WM relies heavily on explicit proprioception, suffering severe performance degradations when coordinate inputs are removed—dropping from $75\%$ to $45\%$ on Two-Room and collapsing from $45\%$ to $19\%$ on Push-T. Because DINO-WM drives planning via latent-space matching, coordinate embeddings actively bias both transition dynamics and cost calculation, leaving the planner vulnerable to spatial ambiguity when deprived of explicit coordinates. 

In contrast, \ours{} demonstrates near-complete invariance to proprioceptive signals, maintaining practically identical success rates on Two-Room ($73\%$ vs.\ $74\%$) and Push-T ($85\%$ vs.\ $83\%$). Because our planner evaluates cost directly on decoded geometric masks rather than feature-space distances, coordinate embeddings do not interfere with goal verification. Consequently, in the absence of proprioception, \ours{} decisively outperforms DINO-WM across all benchmarks (e.g., $83\%$ vs.\ $19\%$ on Push-T), demonstrating superior spatial robustness from visual information alone.

\subsection{Failure Modes of End-to-End JEPAs Under Mask Goals}
\label{sec:end_to_end_jepa_masks}

To empirically validate why end-to-end JEPA architectures cannot be readily adapted to mask-based planning, we evaluate mask-conditioned variants of PLDM~\citep{sobal2025pldm} and LeWM~\citep{maes2026lewm}. In this setting, the terminal goal image is replaced with a synthetic binary canvas of the destination mask, identical to the protocol used for DINO-WM mask-based.

\begin{table*}[!ht]
  \caption{Task success rates (\%) across benchmarks for JEPA world models adapted to binary destination mask goals. Both end-to-end models collapse to performance comparable to a random policy due to representational breakdown on non-natural visual inputs.}
  \label{tab:jepa_mask_comparison}
  \centering
  \small
  \setlength{\tabcolsep}{.8em}
  \begin{tabular}{l c c c c c c}
    \toprule
    Model & Goal Type & JEPA & Two-Room & Reacher & Push-T & OGBench-Cube \\
    \midrule
    Random & -- & -- & $0 \pm 0$ & $10 \pm 5$ & $2 \pm 2$ & $48 \pm 3$ \\
    \midrule
    LeWM  & Masks & \textcolor{ForestGreen}\checkmark & $4 \pm 0$ & $9 \pm 2$ & $5 \pm 2$ & $45 \pm 5$ \\
    PLDM  & Masks & \textcolor{ForestGreen}\checkmark & $0 \pm 0$ & $11 \pm 3$ & $1 \pm 2$ & $42 \pm 2$ \\
    DINO-WM & Masks & \textcolor{ForestGreen}\checkmark & \textbf{45 $\pm$ 2} & \textbf{22 $\pm$ 5} & \textbf{19 $\pm$ 1} & \textbf{42 $\pm$ 2} \\
    \bottomrule
  \end{tabular}
\end{table*}

As shown in Table~\ref{tab:jepa_mask_comparison}, both LeWM and PLDM completely collapse when conditioned on binary destination masks, yielding success rates indistinguishable from a random policy across all evaluated environments. Unlike DINO-WM, which relies on a frozen foundation model (DINOv2) trained on extensive, diverse imagery, LeWM and PLDM train their visual encoders entirely from scratch on domain-specific environment rollouts. Consequently, their learned latent representations are highly overfitted to the continuous visual distribution of the environment. Ingesting an artificial, high-contrast binary canvas induces severe out-of-distribution representational distortion, destroying the latent geometry and rendering latent MPC distance costs completely uninformative. This empirical collapse justifies focusing our primary world model baseline on DINO-WM.

\section{Runtime and Computational Overhead}
Table~\ref{tab:eval_times} reports the average evaluation times across all benchmarks. Comparing DINO-WM to our latent MSE variant highlights the baseline architectural overhead: our framework builds on SAM 3, which features a substantially larger parameter count (840.4M vs.\ 22.1M) and latent embedding dimension (1024 vs.\ 384) than the lightweight DINOv2-Small backbone. Here, the heavier backbone increases the cost of initial frame encoding, whereas the higher embedding dimension directly amplifies the computational burden of rollout predictions during planning. Furthermore, transitioning from latent-space evaluation (\ours~(MSE)) to full mask-based planning (\ours) incurs additional overhead from the explicit mask decoding step required at every candidate rollout. This highlights a fundamental design trade-off: moving away from the rigid requirement of privileged goal images toward a more practical and user-friendly interface necessitates accepting higher computational overhead during trajectory optimization, driven by the demands of larger vision backbones and repeated mask decodings.
\begin{table*}[!t]
  \caption{\textbf{Inference and planning runtimes across benchmarks.} Average evaluation time (s) across different task environments. Latent-based models plan directly in feature space from image goals, while our full model evaluates explicit mask targets.}
  \label{tab:eval_times}
  \centering
  \small
  \setlength{\tabcolsep}{0.45em}
  \begin{tabular}{l c c c c c}
    \toprule
    Model & Goal Type & Two-Room & Reacher & Push-T & OGBench-Cube \\
    \midrule
    DINO-WM & Image & \textbf{714.3 $\pm$ 8.8} & \textbf{1380.8 $\pm$ 49.7} & \textbf{3335.6 $\pm$ 38.8} & \textbf{1280.7 $\pm$ 13.0} \\
    \ours~(MSE) & Image & 1518.3 $\pm$ 17.2 & 2212.9 $\pm$ 76.2 & 5544.0 $\pm$ 159.8 & 1920.3 $\pm$ 10.9 \\
    \rowcolor{OurColor}
    \ours & Mask & 2056.9 $\pm$ 38.3 & 3190.1 $\pm$ 95.0 & 7213.6 $\pm$ 38.2 & 2320.6 $\pm$ 27.8 \\
    \bottomrule
  \end{tabular}
\end{table*}

\section{Failure Cases Analysis}
\label{sec:failure_modes}

\begin{figure*}[!ht]
    \centering
    \setlength{\tabcolsep}{1pt} % Minimal horizontal space between frame images
    \renewcommand{\arraystretch}{0.5} % Adjust vertical padding between rows

    % ==========================================
    % 1. Push-T Qualitative Comparison
    % ==========================================
    \begin{subtable}{\textwidth}
        \centering
        % \caption*{\small \textbf{(a) Push-T}: \ours Agent Execution vs. Ground-Truth Dataset Trajectory}
        \vspace{-2mm}
        \begin{tabular}{c cccccccccc}
            \scriptsize \textbf{A)} &
            \includegraphics[width=0.091\textwidth]{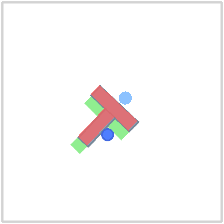} &
            \includegraphics[width=0.091\textwidth]{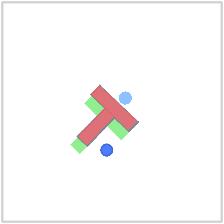} &
            \includegraphics[width=0.091\textwidth]{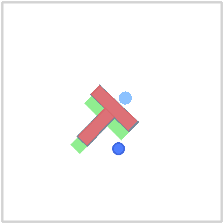} &
            \includegraphics[width=0.091\textwidth]{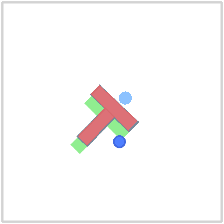} &
            \includegraphics[width=0.091\textwidth]{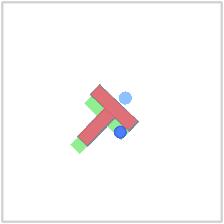} &
            \includegraphics[width=0.091\textwidth]{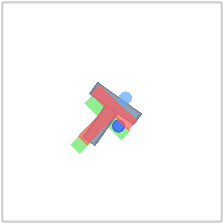} &
            \includegraphics[width=0.091\textwidth]{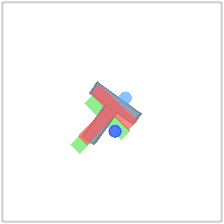} &
            \includegraphics[width=0.091\textwidth]{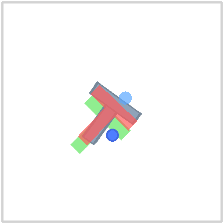} &
            \includegraphics[width=0.091\textwidth]{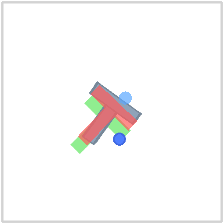} &
            \includegraphics[width=0.091\textwidth]{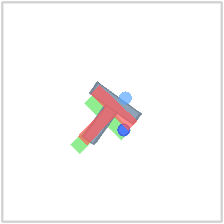} 
            % \\
            % \rotatebox{90}{\scriptsize \textbf{Dataset}} &
            % \includegraphics[width=0.091\textwidth]{imgs/frame_qualitatives_errors/sam3_pusht/dataset0.png} &
            % \includegraphics[width=0.091\textwidth]{imgs/frame_qualitatives_errors/sam3_pusht/dataset1.png} &
            % \includegraphics[width=0.091\textwidth]{imgs/frame_qualitatives_errors/sam3_pusht/dataset2.png} &
            % \includegraphics[width=0.091\textwidth]{imgs/frame_qualitatives_errors/sam3_pusht/dataset3.png} &
            % \includegraphics[width=0.091\textwidth]{imgs/frame_qualitatives_errors/sam3_pusht/dataset4.png} &
            % \includegraphics[width=0.091\textwidth]{imgs/frame_qualitatives_errors/sam3_pusht/dataset5.png} &
            % \includegraphics[width=0.091\textwidth]{imgs/frame_qualitatives_errors/sam3_pusht/dataset6.png} &
            % \includegraphics[width=0.091\textwidth]{imgs/frame_qualitatives_errors/sam3_pusht/dataset7.png} &
            % \includegraphics[width=0.091\textwidth]{imgs/frame_qualitatives_errors/sam3_pusht/dataset8.png} &
            % \includegraphics[width=0.091\textwidth]{imgs/frame_qualitatives_errors/sam3_pusht/dataset9.png}
        \end{tabular}
    \end{subtable}

    \vspace{2mm} % Vertical separation between environments

    % ==========================================
    % 2. OGBench-Cube Qualitative Comparison
    % ==========================================
    \begin{subtable}{\textwidth}
        \centering
        % \caption*{\small \textbf{(b) OGBench-Cube}: \ours Agent Execution vs. Ground-Truth Dataset Trajectory}
        \vspace{-2mm}
        \begin{tabular}{c cccccccccc}
            \scriptsize \textbf{B)} &
            \includegraphics[width=0.091\textwidth]{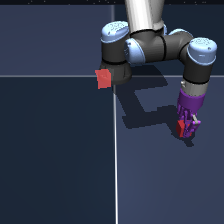} &
            \includegraphics[width=0.091\textwidth]{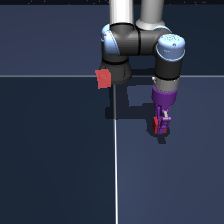} &
            \includegraphics[width=0.091\textwidth]{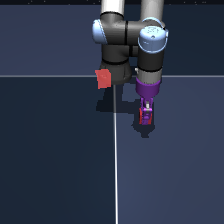} &
            \includegraphics[width=0.091\textwidth]{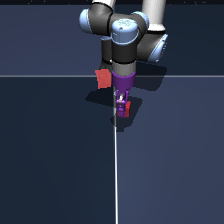} &
            \includegraphics[width=0.091\textwidth]{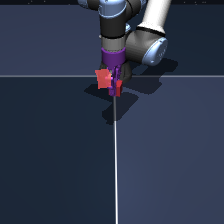} &
            \includegraphics[width=0.091\textwidth]{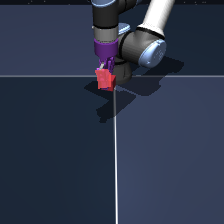} &
            \includegraphics[width=0.091\textwidth]{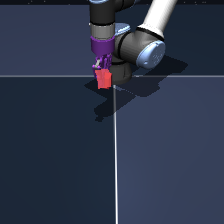} &
            \includegraphics[width=0.091\textwidth]{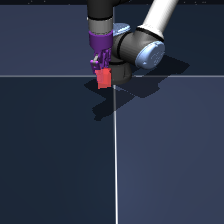} &
            \includegraphics[width=0.091\textwidth]{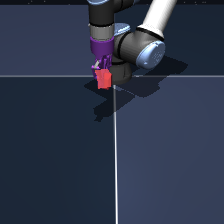} &
            \includegraphics[width=0.091\textwidth]{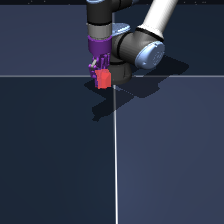} 
            % \\
            % \rotatebox{90}{\scriptsize \textbf{Dataset}} &
            % \includegraphics[width=0.091\textwidth]{imgs/frame_qualitatives_errors/sam3_cube/dataset0.png} &
            % \includegraphics[width=0.091\textwidth]{imgs/frame_qualitatives_errors/sam3_cube/dataset1.png} &
            % \includegraphics[width=0.091\textwidth]{imgs/frame_qualitatives_errors/sam3_cube/dataset2.png} &
            % \includegraphics[width=0.091\textwidth]{imgs/frame_qualitatives_errors/sam3_cube/dataset3.png} &
            % \includegraphics[width=0.091\textwidth]{imgs/frame_qualitatives_errors/sam3_cube/dataset4.png} &
            % \includegraphics[width=0.091\textwidth]{imgs/frame_qualitatives_errors/sam3_cube/dataset5.png} &
            % \includegraphics[width=0.091\textwidth]{imgs/frame_qualitatives_errors/sam3_cube/dataset6.png} &
            % \includegraphics[width=0.091\textwidth]{imgs/frame_qualitatives_errors/sam3_cube/dataset7.png} &
            % \includegraphics[width=0.091\textwidth]{imgs/frame_qualitatives_errors/sam3_cube/dataset8.png} &
            % \includegraphics[width=0.091\textwidth]{imgs/frame_qualitatives_errors/sam3_cube/dataset9.png}
        \end{tabular}
    \end{subtable}

    \vspace{2mm}

    % ==========================================
    % 3. Reacher Qualitative Comparison
    % ==========================================
    \begin{subtable}{\textwidth}
        \centering
        % \caption*{\small \textbf{(c) Reacher}: \ours Agent Execution vs. Ground-Truth Dataset Trajectory}
        \vspace{-2mm}
        \begin{tabular}{c cccccccccc}
            \scriptsize \textbf{C)} &
            \includegraphics[width=0.091\textwidth]{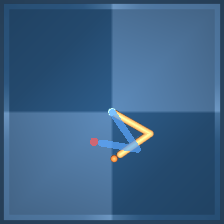} &
            \includegraphics[width=0.091\textwidth]{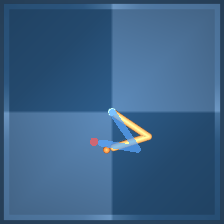} &
            \includegraphics[width=0.091\textwidth]{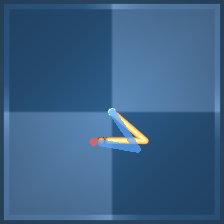} &
            \includegraphics[width=0.091\textwidth]{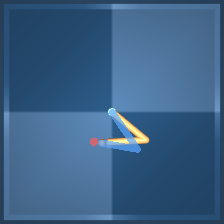} &
            \includegraphics[width=0.091\textwidth]{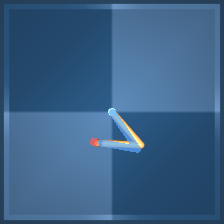} &
            \includegraphics[width=0.091\textwidth]{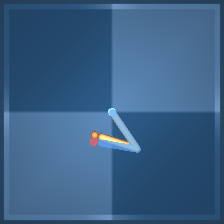} &
            \includegraphics[width=0.091\textwidth]{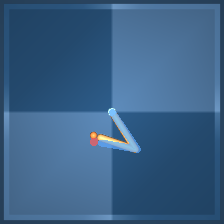} &
            \includegraphics[width=0.091\textwidth]{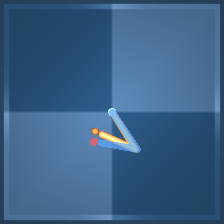} &
            \includegraphics[width=0.091\textwidth]{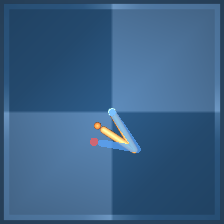} &
            \includegraphics[width=0.091\textwidth]{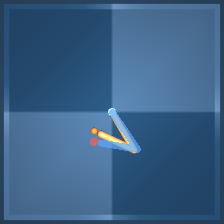} 
            % \\
            % \rotatebox{90}{\scriptsize \textbf{Dataset}} &
            % \includegraphics[width=0.091\textwidth]{imgs/frame_qualitatives_errors/sam3_reacher/dataset0.png} &
            % \includegraphics[width=0.091\textwidth]{imgs/frame_qualitatives_errors/sam3_reacher/dataset1.png} &
            % \includegraphics[width=0.091\textwidth]{imgs/frame_qualitatives_errors/sam3_reacher/dataset2.png} &
            % \includegraphics[width=0.091\textwidth]{imgs/frame_qualitatives_errors/sam3_reacher/dataset3.png} &
            % \includegraphics[width=0.091\textwidth]{imgs/frame_qualitatives_errors/sam3_reacher/dataset4.png} &
            % \includegraphics[width=0.091\textwidth]{imgs/frame_qualitatives_errors/sam3_reacher/dataset5.png} &
            % \includegraphics[width=0.091\textwidth]{imgs/frame_qualitatives_errors/sam3_reacher/dataset6.png} &
            % \includegraphics[width=0.091\textwidth]{imgs/frame_qualitatives_errors/sam3_reacher/dataset7.png} &
            % \includegraphics[width=0.091\textwidth]{imgs/frame_qualitatives_errors/sam3_reacher/dataset8.png} &
            % \includegraphics[width=0.091\textwidth]{imgs/frame_qualitatives_errors/sam3_reacher/dataset9.png}
        \end{tabular}
    \end{subtable}

    \vspace{2mm}

    % ==========================================
    % 4. Two-Room Qualitative Comparison
    % ==========================================
    \begin{subtable}{\textwidth}
        \centering
        % \caption*{\small \textbf{(d) Two-Room}: \ours Agent Execution vs. Ground-Truth Dataset Trajectory}
        \vspace{-2mm}
        \begin{tabular}{c cccccccccc}
            \scriptsize \textbf{D)} &
            \includegraphics[width=0.091\textwidth]{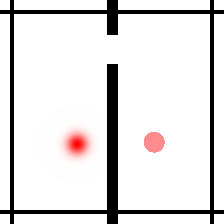} &
            \includegraphics[width=0.091\textwidth]{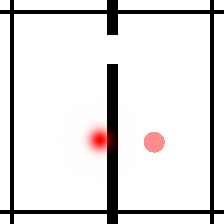} &
            \includegraphics[width=0.091\textwidth]{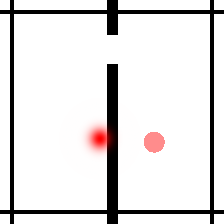} &
            \includegraphics[width=0.091\textwidth]{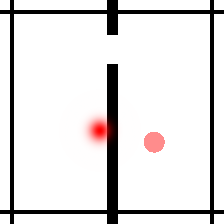} &
            \includegraphics[width=0.091\textwidth]{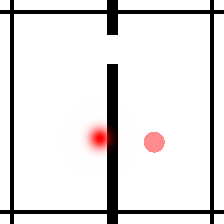} &
            \includegraphics[width=0.091\textwidth]{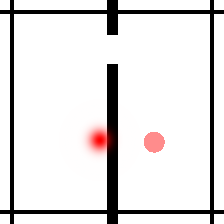} &
            \includegraphics[width=0.091\textwidth]{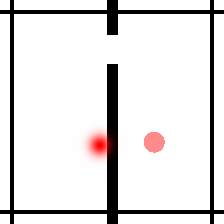} &
            \includegraphics[width=0.091\textwidth]{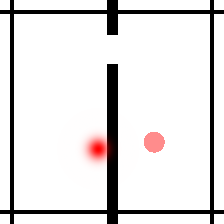} &
            \includegraphics[width=0.091\textwidth]{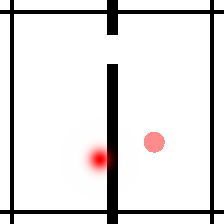} &
            \includegraphics[width=0.091\textwidth]{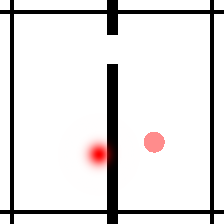} 
            % \\
            % \rotatebox{90}{\scriptsize \textbf{Dataset}} &
            % \includegraphics[width=0.091\textwidth]{imgs/frame_qualitatives_errors/sam3_tworoom/dataset0.png} &
            % \includegraphics[width=0.091\textwidth]{imgs/frame_qualitatives_errors/sam3_tworoom/dataset1.png} &
            % \includegraphics[width=0.091\textwidth]{imgs/frame_qualitatives_errors/sam3_tworoom/dataset2.png} &
            % \includegraphics[width=0.091\textwidth]{imgs/frame_qualitatives_errors/sam3_tworoom/dataset3.png} &
            % \includegraphics[width=0.091\textwidth]{imgs/frame_qualitatives_errors/sam3_tworoom/dataset4.png} &
            % \includegraphics[width=0.091\textwidth]{imgs/frame_qualitatives_errors/sam3_tworoom/dataset5.png} &
            % \includegraphics[width=0.091\textwidth]{imgs/frame_qualitatives_errors/sam3_tworoom/dataset6.png} &
            % \includegraphics[width=0.091\textwidth]{imgs/frame_qualitatives_errors/sam3_tworoom/dataset7.png} &
            % \includegraphics[width=0.091\textwidth]{imgs/frame_qualitatives_errors/sam3_tworoom/dataset8.png} &
            % \includegraphics[width=0.091\textwidth]{imgs/frame_qualitatives_errors/sam3_tworoom/dataset9.png}
        \end{tabular}
    \end{subtable}

    \vspace{1mm}
    \caption{\textbf{Qualitative failure mode analysis across benchmarks.} Representative failure episodes illustrating key planning and perceptual challenges: 
\textbf{A) Push-T:} The planner gets trapped in a local minimum where navigating around the block to achieve an effective pushing angle is penalized by temporary convex hull expansion;
\textbf{B) OGBench-Cube:} Planar 2D mask projections create depth ambiguities where foreground and background cubes overlap deceptively, compounded by end-effector occlusions that degrade decoded mask quality during interaction;
\textbf{C) Reacher:} The task demands fine angular alignment where gIoU struggles to reward millimeter-level corrections, compounded by boundary noise and lower rollout mIoU on thin articulated links;
\textbf{D) Two-Room:} The agent presses against the partition wall toward a destination that is close in Euclidean distance, failing to take the circuitous path through the distant doorway within the finite planning horizon.}
    \label{fig:failure_cases}
\end{figure*}

To better understand the practical boundaries of mask-based visual planning, we examine failure modes across each environment (concrete rollout failure examples are illustrated in Figure~\ref{fig:failure_cases}):

\begin{itemize}
    \item \textbf{Circumnavigation and Multi-Objective Minima (\text{Push-T}):} 
    Failures in \text{Push-T} primarily arise from myopic local minima during path search. When the circular pusher must maneuver behind the T-block to push it effectively, direct trajectories toward the target would disrupt the block's current alignment and temporarily degrade the gIoU. Because the planner operates over a finite horizon $T$, it often struggles to discover paths that circumnavigate the block when doing so causes transient convex hull expansion. Additionally, the optimizer occasionally settles into single-objective minima—bringing the pusher into position while leaving the T-block largely untouched.

    \item \textbf{Non-Convex Path Obstacles (\text{Two-Room}):} 
    In \text{Two-Room}, failures occur when the goal in the adjoining room is physically close in Euclidean distance, but the dividing wall requires detouring through a distant doorway. Trajectories that move toward the doorway temporarily divert away from the destination, expanding the enclosing convex hull and worsening the immediate gIoU cost within the planning window. This leads the agent to press against the partitioning wall rather than committing to the circuitous path through the opening.

    \item \textbf{Fine Spatial Alignment and Terminal Jitter (\text{Reacher}):} 
    In \text{Reacher}, the agent reliably navigates close to the target configuration but frequently fails to stabilize within the tight tolerance threshold. Because the environment demands high-precision angular alignment of thin articulated links, the optimizer tends to exhibit micro-oscillations near the goal rather than converging cleanly. This sensitivity is fundamentally tied to the cost landscape: as shown in Table~\ref{tab:cost_functions}, exact overlap metrics (standard IoU) provide a sharper objective than convex hull penalties for fine-grained endpoint positioning, explaining why both learned models and the Oracle Planner face challenges under gIoU. In addition, for \ours{}, this sensitivity is further compounded by boundary noise on thin links and the lowest rollout mIoU among all benchmarks (Figure~\ref{fig:miou_x_frame}.

    \item \textbf{Planar Ambiguity and Gripper Occlusions (\text{OGBench-Cube}):} 
    In the 3D manipulation setting of \text{OGBench-Cube}, failures stem primarily from the inherent limitations of 2D planar projections and visual occlusions. Because the geometric cost operates purely on 2D masks, the predicted cube mask can achieve a good overlap with the destination mask even when positioned substantially in front of or behind the actual target along the depth axis. This depth ambiguity creates deceptive local optima that could be resolved by extending the geometric cost formulation to 3D representations. In addition, physical occlusions compound this difficulty: when the end-effector approaches or grasps the cube, the gripper frequently obscures the object from the camera's line of sight. This reduces visible surface area and causes the decoded mask to shrink or fall below the confidence threshold $\delta_{\text{conf}}$, starving the MPC optimizer of reliable guidance during critical alignment phases.
\end{itemize}

\section{Mask Decoding Hyperparameters Calibration}
\label{sec:hyperparameters_thresholds}

To extract sharp binary target masks from candidate probability maps produced by the frozen SAM3 mask decoder, we calibrate the pixel-wise mask threshold $\delta_{\text{mask}}$ and candidate confidence threshold $\delta_{\text{conf}}$ per environment. Calibration is performed using a held-out validation set of $500$ episodes, evaluating the initial observation at $t=0$ for each episode against ground-truth object segmentations.

We conduct a grid search over $\delta_{\text{conf}}$ and $\delta_{\text{mask}}$ with a step size of $0.02$, selecting the parameter pair that maximizes the mean Intersection over Union (mIoU). The resulting optimal thresholds used across all planning experiments are reported in Table~\ref{tab:thresholds}.

\begin{table}[!ht]
  \centering
  \caption{\textbf{Calibrated mask decoding thresholds.} Optimal candidate confidence threshold ($\delta_{\text{conf}}$) and pixel binarization threshold ($\delta_{\text{mask}}$) selected via grid search on held-out validation episodes ($t=0$).}
  \label{tab:thresholds}
  \small
  \resizebox{\linewidth}{!}{
  \setlength{\tabcolsep}{1.4em}
  \begin{tabular}{lcc}
    \toprule
    Environment & Conf. Thresh. ($\delta_{\text{conf}}$) & Mask Thresh.($\delta_{\text{mask}}$) \\
    \midrule
    Two-Room     & 0.16 & 0.66 \\
    Reacher      & 0.08 & 0.48 \\
    Push-T       & 0.06 & 0.64 \\
    Cube & 0.04 & 0.64 \\
    \bottomrule
  \end{tabular}
  }
\end{table}

\section{Environment Details \& Success Criteria}
\label{appendix:envs}
Table~\ref{tab:implementation_details} summarizes the environment specifications, dataset characteristics, textual prompt queries used for mask extraction, and online Model Predictive Control hyperparameters across all benchmarks. Below, we describe each environment along with its formal success termination criteria:

\begin{table*}[!ht]
\small
    \centering
    \caption{\textbf{Implementation details and planning solver hyperparameters.} Environment-specific dataset statistics, evaluation horizons, textual prompt queries, and CEM solver parameters across the four benchmark suites. Parameters denoted with a single value across all columns represent shared planning configurations.}
    \label{tab:implementation_details}
    \renewcommand{\arraystretch}{1.15}
    \setlength{\tabcolsep}{10pt}
    \begin{tabular}{l c c c c}
        \toprule
        \textbf{Parameter} 
        & \textbf{Two-Room} 
        & \textbf{Reacher} 
        & \textbf{Push-T} 
        & \textbf{OGBench-Cube} \\
        \midrule
        \multicolumn{5}{l}{\textit{Environment \& Dataset Specifications}} \\
        Dataset size 
        & \makecell[c]{10{,}000 ep.\\($\sim$92 steps/ep.)} 
        & \makecell[c]{10{,}000 ep.\\(200 steps/ep.)} 
        & \makecell[c]{20{,}000 ep.\\($\sim$196 steps/ep.)} 
        & \makecell[c]{10{,}000 ep.\\(200 steps/ep.)} \\
        Goal offset steps & 100 & 25 & 25 & 25 \\
        Evaluation budget & 150 & 50 & 50 & 50 \\
        Evaluation episodes & \multicolumn{4}{c}{50} \\
        Textual prompt queries 
        & \makecell[c]{\texttt{red circle}} 
        & \makecell[c]{\texttt{orange circle} \\ \texttt{yellow stick}} 
        & \makecell[c]{\texttt{gray block} \\ \texttt{blue circle}} 
        & \makecell[c]{\texttt{red cube}} \\
        \midrule
        \multicolumn{5}{l}{\textit{Model Predictive Control (CEM) Configuration}} \\
        Context length ($H$) & 1 & 3 & 3 & 3 \\
        Optimization iterations & 10 & 10 & 30 & 10 \\
        Sampled sequences ($N_{\text{samples}}$) & \multicolumn{4}{c}{300} \\
        Elites ($K$) & \multicolumn{4}{c}{30} \\
        Planning horizon ($T$) & \multicolumn{4}{c}{5 steps (25 environment timesteps)} \\
        Frame skip & \multicolumn{4}{c}{5} \\
        Replanning execution step ($K_{\text{exec}}$) & \multicolumn{4}{c}{1 (Receding-horizon MPC)} \\
        \bottomrule
    \end{tabular}
    \vspace{-0.2cm}
\end{table*}

\begin{itemize}
    \item \textbf{Two-Room}~\citep{sobal2025stresstesting} is a continuous 2D navigation task where a point-mass agent (red disc) must navigate from one room to a destination in the adjoining room through a narrow doorway, achieving success when the agent's Euclidean distance to the goal is within a radius of 16 pixels.

    \item \textbf{Push-T}~\citep{chi2025diffusion} is a planar manipulation benchmark where a circular pusher (blue disc) maneuvers a free-floating T-shaped block into a target pose; an episode is successful when the combined pusher-and-block translation error is below 20 pixels and the block's angular orientation error is strictly within $\pi/9$ radians ($\approx 20^\circ$) of the target pose.

    \item \textbf{OGBench-Cube}~\citep{park2025ogbench} is a continuous 3D tabletop manipulation task where a robotic manipulator must grasp a cube and transport it to a designated spatial position, registering success whenever the cube's 3D Euclidean distance to the target coordinates falls within a 4\,cm radius.

    \item \textbf{Reacher}~\citep{tassa2018deepmind} is a continuous control benchmark from the DeepMind Control Suite where a two-joint planar arm must reach a target configuration, registering a successful execution only when every joint component of the arm lies within 0.05 radians of the target configuration vector.
\end{itemize}

\section{Baselines} 
\label{appendix:baselines}

We contextualize our method against two primary classes of goal-conditioned visual control approaches: latent world models based on Joint-Embedding Predictive Architectures (JEPAs) and model-free offline policy extraction methods.

\subsection{Joint-Embedding Predictive Architectures (JEPAs)}
Rather than generating raw pixels, JEPA-based world models learn an action-conditioned transition model directly in a compact visual embedding space. At test time, planning is formulated as trajectory optimization via the Cross-Entropy Method (CEM), searching for action sequences that minimize the distance between predicted future states and the encoded goal:

\begin{itemize}
    \item \textbf{DINO-WM}~\citep{zhou2024dinowm}: 
    To avoid representation collapse without training an encoder from scratch, DINO-WM leverages a frozen, self-supervised DINOv2 backbone. A transformer predictor is trained exclusively via mean squared error to model dynamics over patch tokens conditioned on past actions:
    \begin{equation}
        \mathcal{L}_{\text{DINO-WM}} = \frac{1}{BT} \sum_{i=1}^B \sum_{t=1}^T \left\| \hat{\mathbf{z}}_{t+1}^{(i)} - \mathbf{z}_{t+1}^{(i)} \right\|_2^2,
    \end{equation}
    where $\mathbf{z}_t$ represents the ground-truth patch embeddings and $\hat{\mathbf{z}}_{t+1}$ is the predicted representation. In downstream planning, candidate action sequences are optimized to minimize the cosine distance or $\ell_2$ error between the final predicted rollout embedding $\hat{\mathbf{z}}_H$ and the target image's latent representation $\mathbf{z}_g$. For fair comparison across vision-centric baselines, we evaluate DINO-WM without extra proprioceptive coordinate inputs.

    \item \textbf{PLDM}~\citep{sobal2025stresstesting}: 
    PLDM trains an action-conditioned world model end-to-end from pixels without relying on pretrained representations. Because jointly training the visual encoder and transition predictor is prone to catastrophic representational collapse, PLDM introduces an expanded regularization suite inspired by VICReg~\citep{bardes2022vicreg}:
\begin{equation}
\begin{split}
    \mathcal{L}_{\text{PLDM}} = \mathcal{L}_{\text{pred}} &+ \alpha \mathcal{L}_{\text{var}} + \beta \mathcal{L}_{\text{cov}} + \gamma \mathcal{L}_{\text{time-sim}} \\
    &+ \zeta \mathcal{L}_{\text{time-var}} + \nu \mathcal{L}_{\text{time-cov}} + \mu \mathcal{L}_{\text{IDM}}.
\end{split}
\end{equation}
    Here, $\mathcal{L}_{\text{var}}$ and $\mathcal{L}_{\text{cov}}$ maintain variance and decorrelation across the feature dimensions within a batch, while $\mathcal{L}_{\text{time-var}}$ and $\mathcal{L}_{\text{time-cov}}$ enforce similar statistics across the temporal horizon. Temporal smoothness is encouraged via $\mathcal{L}_{\text{time-sim}}$, and an auxiliary inverse dynamics model (IDM) objective $\mathcal{L}_{\text{IDM}}$ predicts intermediate actions from consecutive latent pairs to preserve controllable information.

    \item \textbf{LeWM}~\citep{maes2026lewm}: 
    LeWorldModel simplifies end-to-end JEPA learning by replacing multi-term heuristic regularization with a two-component objective:
    \begin{equation}
        \mathcal{L}_{\text{LeWM}} = \mathcal{L}_{\text{pred}} + \lambda \, \text{SIGReg}(Z).
    \end{equation}
    To prevent collapse, the Sketched-Isotropic-Gaussian Regularizer (SIGReg) maps the distribution of latent embeddings toward an isotropic Gaussian prior. It does so tractably by projecting representations onto $M$ random unit-norm 1D directions and minimizing the univariate Epps-Pulley test statistic against standard normality. Planning proceeds by rolling out latent trajectories and optimizing action plans against the encoded goal embedding via CEM.
\end{itemize}

\subsection{Offline Reinforcement Learning \& Imitation Learning}
In contrast to world models that plan in imagination at test time, model-free approaches learn a direct mapping from visual states and goals to action distributions using offline trajectory datasets. Crucially, unlike predictive world models that learn task-agnostic dynamics purely from unannotated transitions—and can thus be trained on arbitrary or exploratory trajectories—these goal-conditioned policy methods require explicit access to goal images already during training and rely on structured, goal-directed demonstration data, rendering them incapable of being trained effectively on random policies. In all implementations, current observations and goal images are pre-encoded into DINOv2 patch features to supply a structured semantic state space:

\begin{itemize}
    \item \textbf{GCBC}~\citep{ghosh2019learning}: 
    Goal-Conditioned Behavioral Cloning acts as a supervised imitation learning baseline. The policy network $\pi_\theta(s_t, g)$ is trained to minimize the mean squared error against demonstrated actions:
    \begin{equation}
        \mathcal{L}_{\text{GCBC}} = \mathbb{E}_{(s_t, a_t, g) \sim \mathcal{D}} \left[ \left\| \pi_\theta(s_t, g) - a_t \right\|_2^2 \right],
    \end{equation}
    conditioned jointly on the encoded current observation $s_t$ and goal embedding $g$.

    \item \textbf{GCIQL}~\citep{kostrikov2021offline}: 
    Goal-Conditioned Implicit Q-Learning is an offline actor-critic framework that avoids querying out-of-distribution actions during training. The state-action value critic $Q_\psi(s_t, a_t, g)$ is updated via standard Bellman regression against a target value network $V_{\bar{\theta}}$, while the value network $V_\theta(s_t, g)$ is learned via expectile regression:
    \begin{equation}
        \mathcal{L}_{V} = \mathbb{E}_{(s_t, a_t, g) \sim \mathcal{D}} \left[ L_\tau^2 \left( Q_{\bar{\psi}}(s_t, a_t, g) - V_\theta(s_t, g) \right) \right],
    \end{equation}
    where $L_\tau^2(u) = |\tau - \mathbf{1}(u < 0)| u^2$ places asymmetric weight on positive prediction errors. Downstream policies $\pi_\theta(s_t, g)$ are subsequently extracted through advantage-weighted regression (AWR).

    \item \textbf{GCIVL}~\citep{park2025ogbench}: 
    Goal-Conditioned Implicit Value Learning eliminates the $Q$-function entirely, directly estimating the optimal value landscape by fitting $V_\theta(s_t, g)$ through bootstrapped expectile regression against a target value network $V_{\bar{\theta}}$:
\begin{equation}
\begin{split}
    \mathcal{L}_{V} = \mathbb{E}_{(s_t, s_{t+1}, g) \sim \mathcal{D}} \big[ L_\tau^2 \big( &r(s_t, g) + \gamma V_{\bar{\theta}}(s_{t+1}, g) \\
    &- V_\theta(s_t, g) \big) \big].
\end{split}
\end{equation}
    The policy is similarly extracted via AWR using the advantage computed directly from the learned state-value network.
\end{itemize}


\end{document}